%% file: paper_draft.tex
\documentclass{article}

\usepackage{graphicx}
\usepackage{amsmath}
\usepackage{amssymb}
\usepackage{algorithm}
\usepackage{algpseudocode}
\usepackage[margin=1in]{geometry}
\usepackage{amsthm}
\usepackage{cleveref}
\usepackage{tikz}
\usepackage{placeins}
\usepackage{url}

\newtheorem{theorem}{Theorem}
\newtheorem{lemma}{Lemma}
\newtheorem{proposition}{Proposition}
\newtheorem{definition}{Definition}

\newcommand{\algname}{RelayFlashAttention}
\newcommand{\cyclic}{CyclicFlashAttention}
\newcommand{\dK}{\ensuremath{\mathbf{dK}}}
\newcommand{\dQ}{\ensuremath{\mathbf{dQ}}}
\newcommand{\dV}{\ensuremath{\mathbf{dV}}}

\title{FlashAttention Backward Pass on a NoC-Connected Core Grid}
\author{Bazyli Klockiewicz\\Tenstorrent, \texttt{bklockiewicz@tenstorrent.com}}
\date{December 2026}

\begin{document}

\maketitle

\begin{abstract}
We describe a scheduling strategy for the causal FlashAttention-2 backward pass that avoids atomic accumulations while perfectly balancing work across cores.
We map this schedule onto a rectangular grid of interconnected cores, keeping key and value blocks and their gradients on the cores in SRAM, while passing query blocks and their gradients only between adjacent cores at each timestep.
This arrangement largely avoids main memory accesses after the initial load, requiring only occasional block swaps.
Our implementation on Tenstorrent Blackhole is compute bound, yet it takes as little as half the bandwidth-based minimum time for FlashAttention-2 implementations that communicate through main memory.
Measured separately, data movement takes as little as one-sixth of this bound, leaving room for further compute optimization.
The resulting kernel also enables an efficient implementation of the ring attention backward pass for context-parallel training on Tenstorrent hardware.
\end{abstract}

\section{Introduction}
FlashAttention \cite{dao2022flashattention} is a widely adopted I/O-aware formulation of scaled dot-product attention \cite{bahdanau2015neural,luong2015effective,vaswani2017attention} for GPUs, particularly important for transformers \cite{vaswani2017attention} with long contexts \cite{liu2023ringattentionblockwisetransformers}.
In the backward pass, FlashAttention-2 \cite{dao2024flashattention} increases parallelism by assigning each block of columns of the attention matrix to a separate thread block and using atomic additions to accumulate the resulting contributions to the query gradient \(\mathbf{dQ}\).
This approach is well suited to NVIDIA GPUs, which support global-memory atomic additions in hardware through the on-chip
L2 cache \cite{nvidia2026nsightprofiling}.
A frequently updated block of \(\mathbf{dQ}\) may remain in this
cache between updates, reducing main-memory traffic.
Still, thread blocks contend for the same memory locations \cite{shah2024flashattention3}, and every contribution adds traffic through the memory hierarchy.
Also, without special care, the order of the floating-point additions, and therefore the result, is nondeterministic \cite{zhuang2022randomness,qiang2026dashdeterministicattentionscheduling}.

Here, we consider chip architectures with a Network-on-Chip (NoC), such as Tenstorrent Blackhole \cite{tenstorrent2026blackholeisa}, which lacks main memory atomic accumulations, but where software-controlled data movement and direct communication between cores provide alternative ways to coordinate gradient accumulation and exploit ample on-chip SRAM.
First, we propose a schedule for the FlashAttention-2 backward pass with causal masking in which no $\mathbf{dQ}_i$ is updated by more than one core in the same timestep, as illustrated in \Cref{tab:scheduling}.
The resulting algorithm, called \emph{\cyclic}, replaces atomic accumulations with a global synchronization mechanism and distributes the work equally across all cores.
Each core is assigned two \emph{column states} $(\mathbf{K}_j, \mathbf{V}_j, \mathbf{dK}_j, \mathbf{dV}_j)$, with a single column state being resident in SRAM at a time.
Only one core per timestep needs to reload its state from main memory, incurring a small memory bandwidth overhead.

\begin{figure}[!htbp]
\begin{center}
\begin{tikzpicture}[
    x=1.8cm,y=1.6cm,
    core/.style={draw, rectangle, minimum width=1.1cm, minimum height=0.7cm},
    arrow/.style={<->, thick},
    spill/.style={<->, very thick, red!70!black},
    reload/.style={->, thick, dotted, blue!60!black},
    kv/.style={->, thick, dashed, green!50!black},
    mem/.style={draw, rectangle, fill=gray!15, minimum width=1.8cm, minimum height=3.4cm,
                text width=1.5cm, align=center}
]

\node[mem] (dram) at (-2.2,0.5) {\textbf{Main Memory}\\[2pt](e.g., DRAM or HBM)};

\node[core] (c2)  at (0,1) {C2};
\node[core] (c4)  at (1,1) {C4};
\node[core] (c6)  at (2,1) {C6};
\node[core] (c8)  at (3,1) {C8};

\node[core] (c1)  at (0,0) {C1};
\node[core] (c3)  at (1,0) {C3};
\node[core] (c5)  at (2,0) {C5};
\node[core] (c7)  at (3,0) {C7};

\draw[arrow] (c2) -- (c4);
\draw[arrow] (c4) -- (c6);
\draw[arrow] (c6) -- (c8);
\draw[arrow] (c8) -- (c7);
\draw[arrow] (c7) -- (c5);
\draw[arrow] (c5) -- (c3);
\draw[arrow] (c3) -- (c1);

\draw[spill] (c2.west) -- (c2.west -| dram.east)
    node[midway, above, font=\scriptsize, text=red!70!black, align=center]
    {spill or load\\$R_i$};
\draw[spill] (c1.west) -- (c1.west -| dram.east)
    node[midway, above, font=\scriptsize, text=red!70!black, align=center]
    {spill or load\\$R_i$};

\draw[reload] (dram.south east) to[out=-40,in=-100]
    node[pos=0.55, below, font=\scriptsize, text=blue!60!black, align=center]
    {occasional load of $R_i$ at start of\\an active streak} (c5.south);

\draw[kv, <->] (dram.north east) to[out=50,in=130,looseness=1.2]
    node[midway, above, font=\scriptsize, text=green!50!black, align=center]
    {occasional swap of $W_j$\\(one per timestep)} (c6.north);

\end{tikzpicture}
\caption{\algname~corresponding to \Cref{tab:scheduling} on a 2D grid of cores ($C=8$).
The packets $R_i=(\mathbf{Q}_i,\mathbf{dO}_i,L_i,D_i,\mathbf{dQ}_i)$ are relayed between adjacent cores along the path without contention.
A packet $R_i$ leaves the relay only between its active streaks, when it is spilled to main memory (e.g., DRAM or HBM) at one of the two path endpoints, C2 or C1. 
The packet can re-enter the relay when its next streak begins, possibly at an interior core, but at most two such packets can re-enter at a timestep.
In addition, one core per timestep swaps its resident column state $W_j = (\mathbf{K}_j,\mathbf{V}_j,\mathbf{dK}_j,\mathbf{dV}_j)$ with main memory.}
\label{fig:parity-snake}
\end{center}
\end{figure}
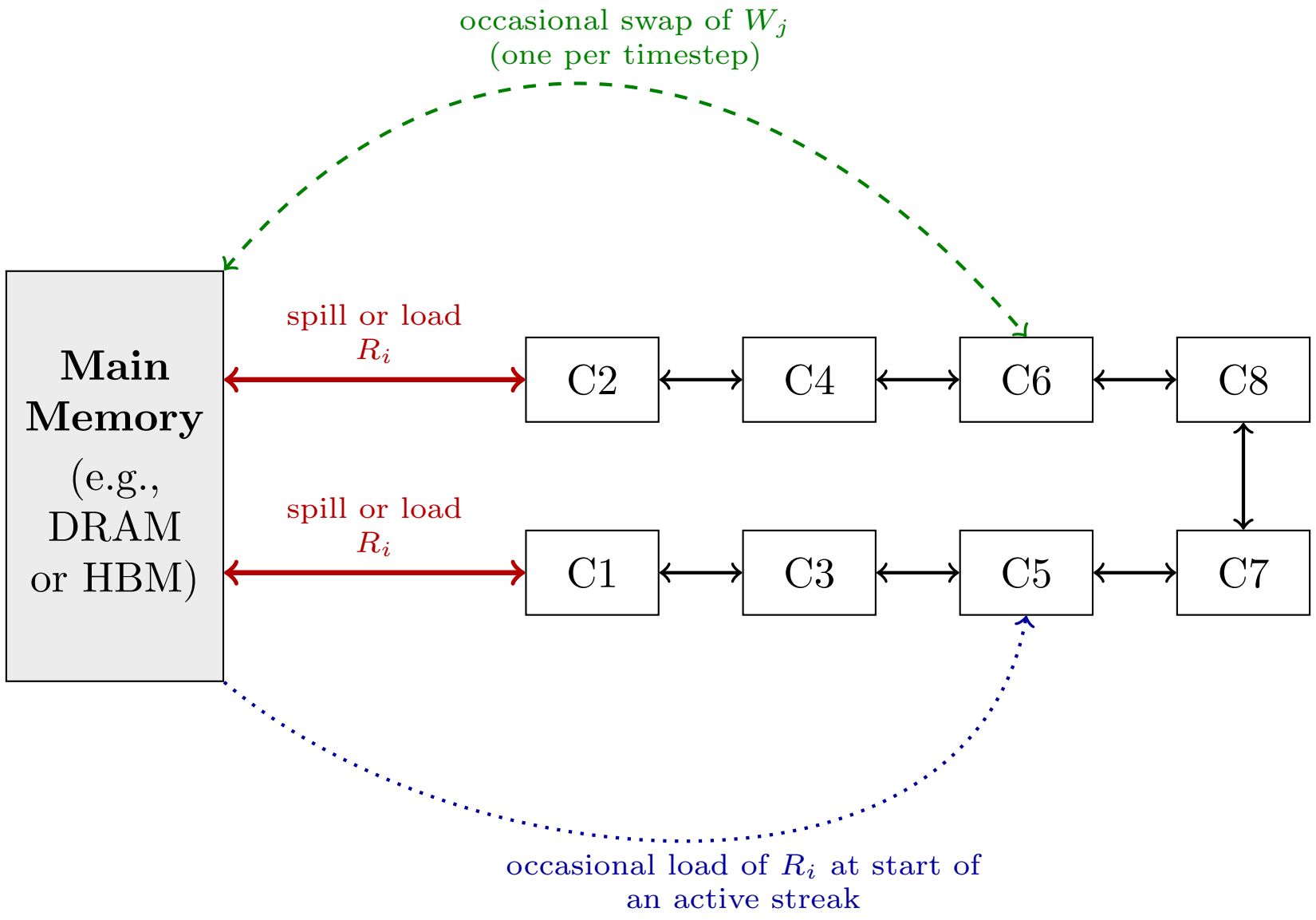

Given \cyclic, we describe a parity-snake ordering of the cores in which successive updates of each $\mathbf{dQ}_i$ occur on neighboring cores.
We thus obtain an algorithm, called \emph{\algname} and illustrated in \Cref{fig:parity-snake}, where $\mathbf{dQ}_i$ and the other blocks needed to update it move between adjacent cores from one timestep to the next, skipping main memory, while the ownership of column states does not change.
Because not every $\mathbf{dQ}_i$ is updated at every timestep, $\mathbf{dQ}_i$ is occasionally written back to main memory and later reloaded, together with the accompanying blocks.
We show, however, that only up to two such reloads occur per timestep, so the main memory bandwidth overhead is small.
Overall, we argue that on Tenstorrent Blackhole, main memory transfers should not bottleneck the relay.

We implement both algorithms on a Tenstorrent Blackhole p150 card.
Previous implementations of the FlashAttention-2 backward pass on the chip were formulated as two kernels to avoid atomic accumulations: one that computes \dK~and \dV, and one that computes \dQ.
Our algorithms implement the backward pass of FlashAttention-2 as a single kernel. In particular, \algname~is compute bound and up to two times faster than the bandwidth-based lower bound for any implementation of FlashAttention-2 that communicates through main memory.
Data movement measured in isolation is up to six times faster than that bound, so the relay has a similar effect to increasing the main memory bandwidth several-fold.
Finally, because a single kernel can be used instead of two, the attention backward pass in context-parallel training \cite{liu2023ringattentionblockwisetransformers} on a ring of chips can be implemented more efficiently.

\begin{table}[htbp]
\centering
\resizebox{\textwidth}{!}{
\begin{tabular}{|l|*{16}{c|}}
\hline
& $\mathbf{K}_{1}/\mathbf{V}_{1}$ & $\mathbf{K}_{2}/\mathbf{V}_{2}$ & $\mathbf{K}_{3}/\mathbf{V}_{3}$ & $\mathbf{K}_{4}/\mathbf{V}_{4}$ & $\mathbf{K}_{5}/\mathbf{V}_{5}$ & $\mathbf{K}_{6}/\mathbf{V}_{6}$ & $\mathbf{K}_{7}/\mathbf{V}_{7}$ & $\mathbf{K}_{8}/\mathbf{V}_{8}$ & $\mathbf{K}_{9}/\mathbf{V}_{9}$ & $\mathbf{K}_{10}/\mathbf{V}_{10}$ & $\mathbf{K}_{11}/\mathbf{V}_{11}$ & $\mathbf{K}_{12}/\mathbf{V}_{12}$ & $\mathbf{K}_{13}/\mathbf{V}_{13}$ & $\mathbf{K}_{14}/\mathbf{V}_{14}$ & $\mathbf{K}_{15}/\mathbf{V}_{15}$ & $\mathbf{K}_{16}/\mathbf{V}_{16}$ \\ \hline
$\mathbf{Q}_{1}$ & 9 & & & & & & & & & & & & & & & \\ \hline
$\mathbf{Q}_{2}$ & 10 & 1 & & & & & & & & & & & & & & \\ \hline
$\mathbf{Q}_{3}$ & 11 & 2 & 10 & & & & & & & & & & & & & \\ \hline
$\mathbf{Q}_{4}$ & 12 & 3 & 11 & 2 & & & & & & & & & & & & \\ \hline
$\mathbf{Q}_{5}$ & 13 & 4 & 12 & 3 & 11 & & & & & & & & & & & \\ \hline
$\mathbf{Q}_{6}$ & 14 & 5 & 13 & 4 & 12 & 3 & & & & & & & & & & \\ \hline
$\mathbf{Q}_{7}$ & 15 & 6 & 14 & 5 & 13 & 4 & 12 & & & & & & & & & \\ \hline
$\mathbf{Q}_{8}$ & 16 & 7 & 15 & 6 & 14 & 5 & 13 & 4 & & & & & & & & \\ \hline
$\mathbf{Q}_{9}$ & 0 & 8 & 16 & 7 & 15 & 6 & 14 & 5 & 13 & & & & & & & \\ \hline
$\mathbf{Q}_{10}$ & 1 & 9 & 0 & 8 & 16 & 7 & 15 & 6 & 14 & 5 & & & & & & \\ \hline
$\mathbf{Q}_{11}$ & 2 & 10 & 1 & 9 & 0 & 8 & 16 & 7 & 15 & 6 & 14 & & & & & \\ \hline
$\mathbf{Q}_{12}$ & 3 & 11 & 2 & 10 & 1 & 9 & 0 & 8 & 16 & 7 & 15 & 6 & & & & \\ \hline
$\mathbf{Q}_{13}$ & 4 & 12 & 3 & 11 & 2 & 10 & 1 & 9 & 0 & 8 & 16 & 7 & 15 & & & \\ \hline
$\mathbf{Q}_{14}$ & 5 & 13 & 4 & 12 & 3 & 11 & 2 & 10 & 1 & 9 & 0 & 8 & 16 & 7 & & \\ \hline
$\mathbf{Q}_{15}$ & 6 & 14 & 5 & 13 & 4 & 12 & 3 & 11 & 2 & 10 & 1 & 9 & 0 & 8 & 16 & \\ \hline
$\mathbf{Q}_{16}$ & 7 & 15 & 6 & 14 & 5 & 13 & 4 & 12 & 3 & 11 & 2 & 10 & 1 & 9 & 0 & 8 \\ \hline
Core & C1 & C2 & C3 & C4 & C5 & C6 & C7 & C8 & C8 & C7 & C6 & C5 & C4 & C3 & C2 & C1 \\ \hline
\end{tabular}
}
\caption{\cyclic~scheduling on $C=8$ cores. The entry in position \((i,j)\) is the timestep at which the block pair \((i,j)\) is processed, given by \(t\equiv i+\frac{T}{2}j \pmod{T+1}\) with $T=2C$. The column assignments partition the \(\mathbf{K}/\mathbf{V}\) blocks across cores.
The timesteps in each row are all different, which means that each $\mathbf{dQ}_i$ is updated by at most one core per timestep. Moreover, the two columns assigned to each core contain every timestep precisely once, meaning that each core is busy at all times and the work is distributed equally.}
\label{tab:scheduling}
\end{table}

\section{FlashAttention with a cyclic schedule for the causal mask}

Given $C$ available cores, we divide $\mathbf{Q}, \mathbf{K}, \mathbf{V} \in \mathbb{R}^{N \times d}$ into $T=2C$ equally sized blocks $\mathbf{Q}_i, \mathbf{K}_j, \mathbf{V}_j,$ where $1 \leq i, j \leq T$ (with the last blocks possibly padded).
There are $T+1$ timesteps in the algorithm, which is given in \Cref{algo:attn-bazyli}.
The gradients $\mathbf{dQ}_i, \mathbf{dK}_j,$ and $\mathbf{dV}_j$ for the pair $(i,j)$ are updated as in the FlashAttention-2 algorithm \cite{dao2024flashattention} at the timestep
\[
t \equiv i + \frac{T}{2}j \pmod{T+1}.
\]
Core $1 \leq c \leq C$ holds the \emph{column states}: 
\[ W_c =(\mathbf{K}_c, \mathbf{V}_c, \mathbf{dK}_c, \mathbf{dV}_c) \text{ and } W_{T-c+1}=(\mathbf{K}_{T-c+1}, \mathbf{V}_{T-c+1}, \mathbf{dK}_{T-c+1}, \mathbf{dV}_{T-c+1}),\] 
with only one of these being in the core's SRAM at a time.
Pairing a long column block with a short one gives each core exactly $T+1$ block pairs.
At the first timestep $t=0$, each core loads a single column state into its SRAM and changes its resident column state exactly twice during the remaining timesteps.
As described in \Cref{thm:cyclic-schedule}, for $t \geq 1$ the reload happens if and only if $i = j$, that is, when the useful arithmetic load is smallest because of the causal mask, so the reload can be partially overlapped with the computations on the other cores. Moreover, only one core performs this reload at each timestep.

\begin{algorithm}[!t]
\caption{\cyclic: FlashAttention-2 Causal Backward Pass with a Cyclic Schedule}
\label{algo:attn-bazyli}
\begin{algorithmic}[1]
\Require Matrices $\mathbf{Q},\mathbf{K},\mathbf{V},\mathbf{O},\mathbf{dO} \in \mathbb{R}^{N\times d}$ in DRAM, vector $L\in\mathbb{R}^N$ in DRAM.
\State Divide the inputs into $T$ blocks of size $ B \times d$, where $T=2C$, \(C\) is the number of participating cores, and $B = \lceil \frac{N}{T} \rceil$.
\State Initialize $\mathbf{dQ},\mathbf{dK},\mathbf{dV}=0$ in DRAM.
\State Compute $D=\mathrm{rowsum}(\mathbf{dO}\circ \mathbf{O})\in\mathbb{R}^{N}$ in DRAM, and divide it into blocks $D_1,\dots,D_T$ of size $B$.

\For{core $1 \le c \le C$ \textbf{in parallel}}
    \For{$0 \le t \le T$}
        \State $m \gets \left(t+\frac{T+2}{2}c\right)\bmod (T+1)$.
        \If{$m \ge c$}
            \State $i \gets m$, \quad $j \gets c$.
        \Else
            \State $i \gets m-c+T+1$, \quad $j \gets T-c+1$.
        \EndIf

        \If{the resident column block is not \(j\)}
            \State Write the resident $\mathbf{dK},\mathbf{dV}$ blocks (if any) to DRAM.
            \State Load $W_j = \left(\mathbf{K}_j,\mathbf{V}_j,\mathbf{dK}_j,\mathbf{dV}_j\right)$ from DRAM to SRAM.
        \EndIf

        \State Load $\mathbf{Q}_i,\mathbf{dO}_i,L_i,D_i$ from DRAM to SRAM.
        \State Compute $\mathbf{S}_i^{(j)}=\mathbf{Q}_i\mathbf{K}_j^T \in \mathbb{R}^{B\times B}$, applying the intra-block causal mask if \(i=j\).
        \State Compute $\mathbf{P}_i^{(j)}=\exp(\mathbf{S}_i^{(j)}-L_i)\in\mathbb{R}^{B\times B}$.
        \State Compute $\mathbf{dP}_i^{(j)}=\mathbf{dO}_i\mathbf{V}_j^T\in\mathbb{R}^{B\times B}$.
        \State Compute $\mathbf{dS}_i^{(j)}=\mathbf{P}_i^{(j)}\circ(\mathbf{dP}_i^{(j)}-D_i)\in\mathbb{R}^{B\times B}$.

        \State Load $\mathbf{dQ}_i$ from DRAM to SRAM.
        \State Update $\mathbf{dQ}_i \gets \mathbf{dQ}_i + \mathbf{dS}_i^{(j)}\mathbf{K}_j$.
        \State Write $\mathbf{dQ}_i$ back to DRAM.

        \State \textbf{Barrier Arrive}
        \State Compute $\mathbf{dV}_j \gets \mathbf{dV}_j + (\mathbf{P}_i^{(j)})^T\mathbf{dO}_i$.
        \State Compute $\mathbf{dK}_j \gets \mathbf{dK}_j + ({\mathbf{dS}_i^{(j)}})^T\mathbf{Q}_i$.
        \State \textbf{Barrier Wait}
    \EndFor

    \State Write any resident $\mathbf{dK},\mathbf{dV}$ blocks to DRAM.
\EndFor
\State \textbf{Return} $\mathbf{dQ},\mathbf{dK},\mathbf{dV}$.
\end{algorithmic}
\end{algorithm}

\begin{theorem}
\label{thm:cyclic-schedule}
The cyclic schedule above computes the correct causal backward pass, producing all three gradients \(\mathbf{dQ},\mathbf{dK},\mathbf{dV}\) without requiring atomic accumulations. More precisely:
\begin{enumerate}
    \item the schedule visits \textbf{exactly the set of causal block pairs}, each once,
    \[
    \{(i,j): 1 \le j \le i \le T\};
    \]
    \item at every timestep, different cores are assigned different row blocks \(\mathbf{Q}_i\), so \textbf{one global synchronization per timestep is sufficient} to avoid race conditions on \(\mathbf{dQ}\);
    \item the schedule is \textbf{perfectly balanced in the number of block pairs}: each core processes exactly \(T+1\) block pairs, including exactly two diagonal blocks;
    \item the column states $W_j$ \textbf{can reside in SRAM} in the following sense:
    \begin{enumerate}
        \item each column state \(j\in\{1,\dots,T\}\) is assigned to a unique core;
        \item for every timestep \(t\in\{1,\dots,T\}\), exactly one core changes its resident column state, and each core does so exactly twice during the execution;
        \item for \(t \ge 1\), every such reload occurs at a diagonal block \((i,i)\), where the useful arithmetic workload is smallest because of the intra-block causal mask, and every diagonal block triggers one.
    \end{enumerate}
\end{enumerate}
\end{theorem}
The proof is given in \Cref{app:main-proof}.

\section{Collision-free relay on a parity-snake core placement}

\begin{figure}
\begin{center}
\begin{tikzpicture}[
    x=1.8cm,y=1.6cm,
    core/.style={draw, rectangle, minimum width=1.1cm, minimum height=0.7cm},
    arrow/.style={<->, thick}
]

\node[core] (c2)  at (0,2) {C2};
\node[core] (c4)  at (1,2) {C4};
\node[core] (c6)  at (2,2) {C6};
\node[core] (c8)  at (3,2) {C8};
\node[core] (c10) at (4,2) {C10};

\node[core] (c11) at (0,1) {C11};
\node[core] (c13) at (1,1) {C13};
\node[core] (c15) at (2,1) {C15};
\node[core] (c14) at (3,1) {C14};
\node[core] (c12) at (4,1) {C12};

\node[core] (c9)  at (0,0) {C9};
\node[core] (c7)  at (1,0) {C7};
\node[core] (c5)  at (2,0) {C5};
\node[core] (c3)  at (3,0) {C3};
\node[core] (c1)  at (4,0) {C1};

\draw[arrow] (c2)  -- (c4);
\draw[arrow] (c4)  -- (c6);
\draw[arrow] (c6)  -- (c8);
\draw[arrow] (c8)  -- (c10);
\draw[arrow] (c10) -- (c12);
\draw[arrow] (c12) -- (c14);
\draw[arrow] (c14) -- (c15);

\draw[arrow] (c15) -- (c13);
\draw[arrow] (c13) -- (c11);
\draw[arrow] (c11) -- (c9);
\draw[arrow] (c9)  -- (c7);
\draw[arrow] (c7)  -- (c5);
\draw[arrow] (c5)  -- (c3);
\draw[arrow] (c3)  -- (c1);

\end{tikzpicture}
\end{center}
\caption{The parity-snake path for $C=15$ cores on a $3\times5$ grid is
$
C2 \to C4 \to C6 \to C8 \to C10 \to C12 \to C14 \to C15
\to C13 \to C11 \to C9 \to C7 \to C5 \to C3 \to C1.
$
Note that a 1D connectivity among the cores is sufficient.
}
\label{fig:parity-snake-2}
\end{figure}
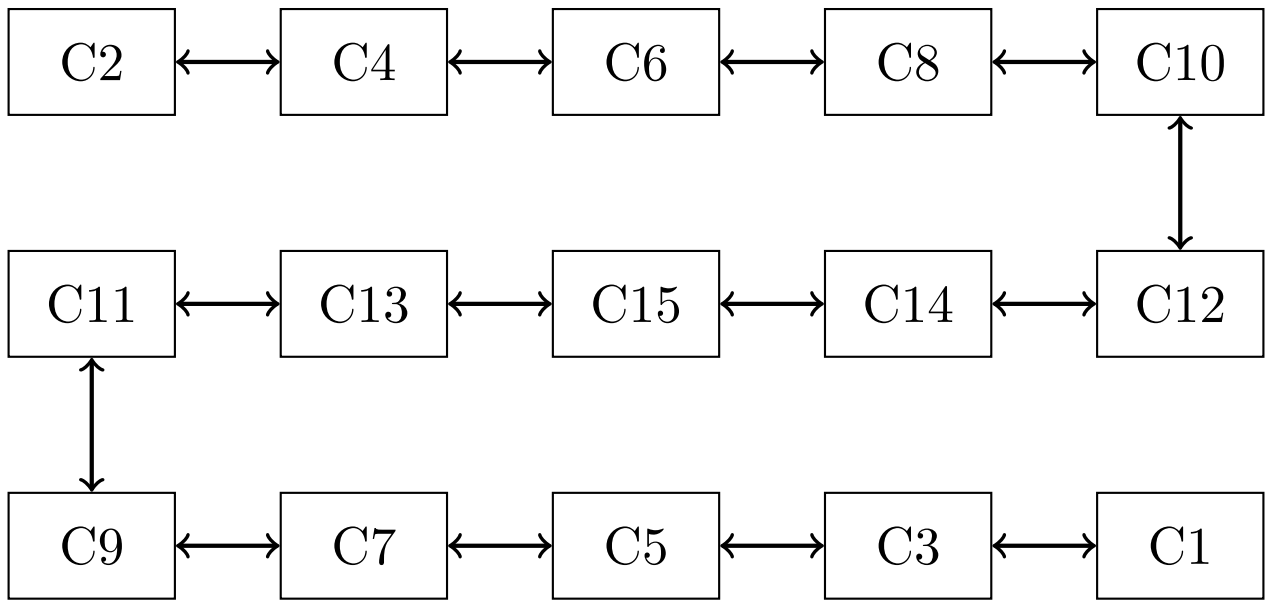

The cyclic schedule in \cyclic~guarantees that no two cores consume the same \emph{row packet}
\[
R_i=(\mathbf{Q}_i,\mathbf{dO}_i,L_i,D_i,\mathbf{dQ}_i)
\]
at the same timestep.
In fact, the schedule exposes a structured communication pattern where, with an appropriate ordering of the cores on the NoC grid, the cores consuming the same packet in two consecutive timesteps are adjacent.
More precisely, the successive consumers of $R_i$ are adjacent in the \emph{parity-snake} ordering that lists the even-numbered cores in increasing order first, and then the odd-numbered cores in decreasing order, as illustrated in \Cref{fig:parity-snake} for $C=8$ and in \Cref{fig:parity-snake-2} for $C=15$.

\begin{lemma}[Locality]
\label{lem:folded-stride-locality}
Suppose that row packet \(R_i\) is processed at timestep \(t\) by core \(c\) and at timestep \(t+1\) by core \(c'\). Then \(c'=c\) or \(c'\) is a neighbor of \(c\) on the parity snake.
\end{lemma}
Thus, if \(R_i\) is consumed at two consecutive timesteps, we may efficiently move it through the NoC between adjacent cores instead of communicating through main memory.
However, packet \(R_i\) participates only in the causal block pairs \((i,j)\), \(1\le j\le i\), and is therefore active at only \(i\) of the \(T+1\) timesteps.
When an active streak ends, $\dQ_i$ is spilled to main memory, and \(R_i\) is loaded again when its next streak begins.
For a given packet, this reload happens at most twice, because the active timesteps form at most three contiguous streaks.

\begin{lemma}[Row-packet active streaks]
\label{lem:row-packet-active-streaks}
Fix a row block \(i\). The set of timesteps at which row \(i\) is active,
\[
A_i
=
\left\{
\left(i+\frac{T}{2}j\right)\bmod(T+1)
:
1\le j\le i
\right\},
\]
is a union of at most three contiguous intervals in \(\{0,1,\dots,T\}\).
\end{lemma}

Across all packets, at most two row packets are loaded from main memory per timestep, except at the first timestep, when each core loads one.

\begin{lemma}[Row-packet loads per timestep]
\label{lem:loads-per-timestep}
At every timestep \(t\ge 1\), at most two row packets begin a new active streak. 
\end{lemma}
At a given timestep, the packets that are not spilled to main memory do not all move in the same direction along the parity-snake path: a packet may travel along the snake and later return along it, and different packets move in opposite directions at the same time.
The relay pattern is, however, fully prescribed at compile time, and every transfer in the relay is a predictable nearest-neighbor transfer.
Importantly, there are no collisions in the relay.

\begin{lemma}[No-collision property]
\label{lem:noc-collision-free}
Between two consecutive timesteps, every link of the parity-snake path is traversed by at most one row packet.
\end{lemma}

Overall, we obtain a deterministic relay-based implementation of the FlashAttention-2 backward pass, without changing the arithmetic work or the ownership of \(\mathbf{dK},\mathbf{dV}\) from the cyclic schedule. The algorithm is given in \Cref{algo:row-packet-relay}. A version that spells out the arithmetic needed at compile time is given in \Cref{algo:relay-explicit}.

The roles of rows and columns can also be swapped. The causal mask is symmetric under $(i,j)\mapsto(T+1-j,\,T+1-i)$, so the same schedule gives a version in which the row packets stay resident and the column states are relayed. We relay the row packets because they are smaller: with our data types, a column state takes $12Bd$ bytes and a row packet $8Bd+8B$ bytes (\Cref{app:traffic}).

\subsection{NoC contention between the relay and block reloads}

Even though the relay itself is collision free, there may still be link contention because of the reloaded row packets or column states.
Some of it may be unavoidable, because on architectures such as Tenstorrent Blackhole the traffic to and from main memory is spread across the NoC links that lead to the DRAM ports.
However, in the parity-snake ordering, there is no direct contention between the relay and either of the two kinds of block reloads at the participating cores.
First, if a core receives its row packet from main memory at a given timestep, it does not receive the packet in the relay at that timestep.
Second, reloads of column states that happen when $i=j$ do not directly collide with the relay either.

\begin{proposition}
\label{prop:diagonal-no-relay}
The core performing computations for $i=j$ at timestep $t$ either has held the corresponding row packet since the previous timestep or begins an active streak at $t$, in which case it loads its row packet from main memory. In particular, it does not participate in the relay at $t$.
\end{proposition}

\subsection{Spilling at endpoint cores and avoiding chip-wide synchronization}
\Cref{algo:row-packet-relay} retains the barrier that \Cref{algo:attn-bazyli} needs for synchronization.
Although on Tenstorrent Blackhole a chip-wide synchronization was cheap in our experiments,
the row-packet relay can be implemented without it.
The key observation is that the row packet itself provides the synchronization within an active streak: a core cannot consume \(R_i\) until the previous consumer has forwarded the updated packet.
The only remaining ordering issue occurs when \(\mathbf{dQ}_i\) is spilled to DRAM
between two active streaks. In that case, the first consumer of the later streak
must not reload \(R_i\) before the previous streak has written back the updated
\(\mathbf{dQ}_i\). 
The cyclic schedule has a useful endpoint property that makes
this synchronization cheap.

\begin{lemma}[Endpoint spill property]
\label{lem:endpoint-spill-property}
Every active streak of a row packet that is followed by a later active streak
ends at core \(1\) or core \(2\).
\end{lemma}
By the endpoint spill property, inter-streak DRAM spills can be coordinated using two global monotone counters (or semaphores), $E_1$ and $E_2$. Only endpoint core \(e\) advances \(E_e\), which records the largest timestep whose spill it has completed and made visible to later readers. When reloading a row packet whose previous active streak ended at timestep \(t'\) on core \(e\), the consumer waits until \(E_e \geq  t'\). Because each endpoint processes timesteps in order, this ensures that the required spill is complete and visible.
The barrier-free version of the algorithm is given in \Cref{algo:relay-no-barrier}.

\subsection{Implications for the Tenstorrent Blackhole chip}
The Blackhole chip of a Tenstorrent p150 card has 120 cores on a NoC-connected rectangular grid \cite{tenstorrent2026blackholespecs}.
In our experiments, we reserve one column of ten cores for dispatching kernels, so the computations are performed on the remaining $11\times10$ grid of 110 cores.
The chip has two NoCs, each a unidirectional 2D torus, so two neighboring cores are connected by one link in each direction \cite{tenstorrent2026blackholeisa}.
The bandwidth of a link is approximately 86.4 GB/s (64 bytes per cycle at 1.35 GHz).
The cores of the grid are not all physically adjacent: in each row of our grid, one pair of consecutive cores is separated by two columns of non-Tensix tiles (DRAM ports, and CPU and management tiles) and is three links apart.
These links are not used by any other edge of the parity snake, so the relay remains collision free.
The chip's main memory is GDDR6 DRAM with a total bandwidth of 512 GB/s \cite{tenstorrent2026blackholespecs}, in eight banks that are each reachable through three DRAM ports \cite{tenstorrent2026blackholeisa}.
In addition, each core has 1.5 MB of SRAM \cite{tenstorrent2026blackholeisa}.
The chip is designed to overlap communication with computation through independent asynchronous reads and writes.
From a pure bandwidth perspective, the transfers to and from main memory are also unlikely to bottleneck the parity-snake relay.
Note that at every timestep except the first and the last, the reads and writes to main memory amount to at most about 5.5 row packets (\Cref{app:traffic}), which is similar to the ratio of the total DRAM bandwidth to the bandwidth of a single NoC link (around six).
The endpoint spill property also suggests a mapping of the parity snake to the core grid in which C1 and C2 are next to a column of DRAM ports. On Tenstorrent Blackhole, a plain serpentine mapping on a grid with an even number of rows places both of them in the column adjacent to the DRAM ports.

Overall, the algorithm follows a design philosophy for memory-heavy algorithms in which data stays on the chip as much as possible and moves between neighboring cores between computations, exploiting the distributed bandwidth of the NoC.
Transfers to and from main memory are limited so that they do not bottleneck the algorithm.
When such efficient communication is ensured, the implementation is more likely to be compute bound, which leaves room for compute optimizations, although these are not covered in this paper.
The proofs of the statements in this section are given in \Cref{app:row-packet-proofs}.

\begin{algorithm}[htbp]
\caption{\algname: FlashAttention-2 Causal Backward Pass with a Row-Packet Relay}
\label{algo:row-packet-relay}
\begin{algorithmic}[1]
\Require \(\mathbf{Q},\mathbf{K},\mathbf{V},\mathbf{O},\mathbf{dO}\in\mathbb{R}^{N\times d}\) in DRAM, \(L\in\mathbb{R}^N\) in DRAM.
\State Divide tensors into \(T=2C\) row/column blocks, where \(C\) is the number of cores.
\State Initialize \(\mathbf{dQ},\mathbf{dK},\mathbf{dV}=0\) in DRAM.
\State Compute \(D=\mathrm{rowsum}(\mathbf{dO}\circ\mathbf{O})\) in DRAM.
\State Use the cyclic schedule and column ownership from \Cref{algo:attn-bazyli}.
\State Place the cores so that the parity-snake path is local.

\For{core \(1\le c\le C\) \textbf{in parallel}}
    \For{\(0\le t\le T\)}
        \State Determine the scheduled pair \((i,j)\):
        \[
        m\gets \left(t+\frac{T+2}{2}c\right)\bmod(T+1).
        \]
        \If{\(m\ge c\)}
            \State \((i,j)\gets(m,c)\).
        \Else
            \State \((i,j)\gets(m-c+T+1,T-c+1)\).
        \EndIf

        \State Ensure the column state
        \[
        (\mathbf{K}_j,\mathbf{V}_j,\mathbf{dK}_j,\mathbf{dV}_j)
        \]
        is resident on the owner core of column \(j\).

        \State Obtain the row packet
        \[
        R_i=(\mathbf{Q}_i,\mathbf{dO}_i,L_i,D_i,\mathbf{dQ}_i)
        \]
        from the previous consumer along the parity snake if \(t\) is internal
        to an active streak of row \(i\); otherwise load \(R_i\) from DRAM.

        \State Compute
        \[
        \mathbf{S}_i^{(j)}=\mathbf{Q}_i\mathbf{K}_j^T,
        \qquad
        \mathbf{P}_i^{(j)}=\exp(\mathbf{S}_i^{(j)}-L_i),
        \]
        applying the intra-block causal mask if \(i=j\).
        \State Compute
        \[
        \mathbf{dP}_i^{(j)}=\mathbf{dO}_i\mathbf{V}_j^T,
        \qquad
        \mathbf{dS}_i^{(j)}
        =
        \mathbf{P}_i^{(j)}\circ(\mathbf{dP}_i^{(j)}-D_i).
        \]

        \State Update
        \[
        \mathbf{dQ}_i\gets \mathbf{dQ}_i+\mathbf{dS}_i^{(j)}\mathbf{K}_j.
        \]

        \State \textbf{Barrier Arrive}

        \State Update
        \[
        \mathbf{dV}_j\gets \mathbf{dV}_j+(\mathbf{P}_i^{(j)})^T\mathbf{dO}_i,
        \qquad
        \mathbf{dK}_j\gets \mathbf{dK}_j+(\mathbf{dS}_i^{(j)})^T\mathbf{Q}_i.
        \]

        \State \textbf{Barrier Wait}

        \If{row \(i\) is also active at timestep \(t+1\)}
            \State Forward the updated packet \(R_i\) to the next parity-snake consumer.
        \Else
            \State Write \(\mathbf{dQ}_i\) to DRAM and optionally evict \(R_i\).
        \EndIf
    \EndFor
    \State Write any resident \(\mathbf{dK},\mathbf{dV}\) blocks to DRAM.
\EndFor

\State \textbf{Return} \(\mathbf{dQ},\mathbf{dK},\mathbf{dV}\).
\end{algorithmic}
\end{algorithm}

\section{Experiments on Tenstorrent Blackhole p150}

\subsection{Kernel}
We implement both \cyclic~and \algname~as kernels on the Tenstorrent Blackhole chip. The goal is to illustrate the properties of the algorithms, leaving detailed profiling for future work.
To understand the data movement, for each algorithm we also run a \emph{movement-only} experiment that skips the computations completely. For \algname, we also consider a \emph{compute-only} experiment that performs equivalent computations on dummy core-resident tensors but skips the communication.
We consider seven scenarios with varying $N$, $d$ and number of heads. For multiple heads, each head's gradients are computed on a separate subgrid of cores.

Both implementations perform the arithmetic operations in a similar way. As an objective reference, we also consider a theoretical lower bound on the execution time of FlashAttention-2 when the row packets are communicated through main memory. The bound is derived in \Cref{app:traffic}. It does not depend on the order in which the block pairs are processed, so it is a baseline for FlashAttention-2 on any machine with 512 GB/s of main memory bandwidth and no shared cache hierarchy, even if atomic accumulations were available, assuming constant full saturation of the main memory bandwidth.

The results are shown in \Cref{tab:experiments-1}. The \cyclic~implementation is memory bound, while the \algname~implementation is compute bound.
The bound assumes the nominal bandwidth at full saturation, which our memory-bound kernels do not reach.
\algname~is already 1.25 to 2.3 times faster than the theoretical baseline for FlashAttention-2. 
The movement-only experiment runs up to six times faster than that bound, suggesting that compute optimizations (or using faster cores) can additionally speed up the kernel by moving it closer to the movement-only experiment.
To further illustrate the advantage of \algname, in \Cref{tab:transport-equiv-relay} we show the theoretical main memory bandwidth that FlashAttention-2 would need to achieve the same runtimes through main memory, assuming full and constant memory saturation.

\input{transport-tables.tex}

\subsection{Training experiments and comparison to a two-pass approach}
\label{sec:benchmarks}
As mentioned above, because Tenstorrent Blackhole does not support atomic accumulations in main memory, implementing FlashAttention-2 as originally designed for GPUs is not possible.
A standard \emph{two-pass} implementation computes the gradients in two kernels, one that computes \dQ, and one that computes \dK~and \dV.
In the first kernel the row blocks are distributed across the cores: a core keeps $\mathbf{Q}_i$, $\mathbf{dO}_i$, $L_i$, $D_i$ and the accumulator $\mathbf{dQ}_i$ in SRAM, and reads $\mathbf{K}_j,\mathbf{V}_j$ from main memory for every $j\le i$.
In the second kernel the roles are swapped: a core keeps $\mathbf{K}_j,\mathbf{V}_j$ and the accumulators $\mathbf{dK}_j,\mathbf{dV}_j$ in SRAM, and reads $\mathbf{Q}_i,\mathbf{dO}_i,L_i,D_i$ from main memory for every $i\ge j$.
As a result, every gradient block is accumulated in the SRAM of a single core, and no atomic accumulation is needed.
The price is that $\mathbf{S}$, $\mathbf{P}$, $\mathbf{dP}$ and $\mathbf{dS}$ are computed in both kernels, and that each kernel reads one side of every block pair from main memory.
The implementation in the Tenstorrent software stack \cite{tenstorrent2026ttmetalsdpabw} uses blocks of 32 rows for every $N$, so the number of block pairs, and with it the main memory traffic, grows quadratically with $N$, whereas our implementation uses $T=2C$ blocks of up to 128 rows.
The two-pass implementation balances the work under the causal mask by assigning each core pairs of a long and a short row (or column) block.

In contrast, \cyclic~keeps the column states resident, as in the second kernel, and updates $\mathbf{dQ}_i$ in the same pass. \algname~additionally keeps the row packets on the chip.
Both \cyclic~and \algname~enable a single-kernel implementation on Tenstorrent hardware.
Here, we compare \algname~to the current two-pass implementation in the Tenstorrent software stack.

\subsubsection{Single-chip runtimes and main memory bandwidth}
\Cref{tab:kernel-one-chip} shows the comparison between \algname~and the two-pass implementation.
\algname~is several times faster and uses 12 to 55\% of the main memory bandwidth of the two-pass implementation.
The times in \Cref{tab:kernel-one-chip} are those of a whole backward call, which in addition to the kernel of \Cref{tab:experiments-1} includes the computation of $D$ and the initialization of the outputs.

\begin{table}[htbp]\centering\small
\begin{tabular}{lrrrrr}
\hline
heads / key heads, rows, $d$ & \multicolumn{2}{c}{two-pass} & \multicolumn{2}{c}{\algname} & speed-up \\
\cline{2-3}\cline{4-5}
 & ms & GB/s & ms & GB/s & \\
\hline
1 / 1, 7040, 64   & 1.64  & 279 & 1.23  & 32  & 1.3$\times$ \\
1 / 1, 14080, 64  & 6.10  & 296 & 1.87  & 42  & 3.3$\times$ \\
1 / 1, 28160, 64  & 24.10 & 298 & 4.31  & 37  & 5.6$\times$ \\
20 / 10, 5632, 64 & 19.52 & 300 & 4.00  & 164 & 4.9$\times$ \\
32 / 8, 5632, 128 & 53.52 & 329 & 10.54 & 182 & 5.1$\times$ \\
\hline
\end{tabular}
\caption{One backward call on Tenstorrent Blackhole p150, median of seven, averaged over two runs. Both implementations use the 110-core grid; GB/s is the average DRAM bandwidth, i.e.\ the kernel's DRAM traffic divided by its runtime: for the two-pass implementation the two passes together, for \algname~the whole call.}
\label{tab:kernel-one-chip}
\end{table}
\subsubsection{Context-parallel training on a ring of eight chips}

We use \algname~to implement context-parallel training \cite{liu2023ringattentionblockwisetransformers} of nanoGPT \cite{karpathy2026nanogpt} on a ring of eight chips with a zigzag layout \cite{zhuzilin2026ringflashattention,grattafiori2024llama3herdmodels}.
In context-parallel training the sequence is cut across chips, and the key and value blocks travel around a ring together with their gradients.
The causal mask is needed only for the part of the sequence that resides on the given chip; for a part that visits from another chip there is no mask, and every block pair is processed.
In that case no parity-snake placement is necessary: the column states stay on the cores, and the row packets flow through the cores twice, once for each of the two column states of a core.
The same kernel thus serves both cases, and only the schedule differs.

Compared to the two-pass approach, a single kernel is not only faster but also fits the ring better.
Each step of the ring adds one term to every gradient, and in \algname~the row packets and the column states are loaded with their running gradients and written back with the updated ones, so a ring step accumulates in place and is a single kernel launch.

The two-pass baseline is the implementation available in the software stack at the time of the measurements, in which every step of the ring launches the two kernels once for each pair of chunks and accumulates their outputs with separate operations.
\Cref{tab:ring-eight} shows the time of the backward pass of one attention layer on a Tenstorrent TT-LoudBox machine with eight Blackhole p150 cards, for three model shapes.
\algname~is several times faster.
\Cref{tab:training} shows the time of a single training step of nanoGPT with the AdamW optimizer \cite{loshchilov2019decoupledweightdecayregularization}, including both the forward and the backward pass. Both runs use the same forward kernel and the zigzag layout, and differ only in the attention backward pass, which is either the two-pass implementation or \algname.
The difference in the training step is entirely due to the attention backward pass; the rest of the step is identical in both runs, which is why, for the first model, the training step speeds up by 2.8 times while the backward pass alone speeds up by 5.6 times.

\begin{table}[htbp]\centering\small
\begin{tabular}{lrrr}
\hline
heads / key heads, rows per chip, $d$ & two-pass & \algname & speed-up \\
\hline
4 / 4, 4096, 64 & 26.2 ms & 11.0 ms & 2.4$\times$ \\
20 / 10, 5632, 64 & 176.1 ms & 31.2 ms & 5.6$\times$ \\
32 / 8, 5632, 128 & 461.1 ms & 81.4 ms & 5.7$\times$ \\
\hline
\end{tabular}
\caption{The backward pass of ring attention across eight Blackhole chips, batch one, median of seven; both implementations use the zigzag layout.}
\label{tab:ring-eight}
\end{table}

\begin{table}[htbp]\centering\small
\begin{tabular}{lrrrr}
\hline
Model & Batch & Two-pass & \algname & Speed-up \\
\hline
20 / 10 heads of 64, 4 blocks (75M) & 1 & 1062 ms & 383 ms & 2.8$\times$ \\
 & 2 & 2070 ms & 720 ms & 2.9$\times$ \\
 & 4 & 4133 ms & 1438 ms & 2.9$\times$ \\
32 / 8 heads of 128, 2 blocks (Llama 3 8B's attention) & 1 & 1491 ms & 559 ms & 2.7$\times$ \\
 & 2 & 2889 ms & 1080 ms & 2.7$\times$ \\
 & 4 & 5871 ms & 2283 ms & 2.6$\times$ \\
\hline
\end{tabular}
\caption{nanoGPT training step on the ring of eight Blackhole chips, median over the steps after the first.}
\label{tab:training}
\end{table}

\FloatBarrier
\section{Related work}
FlashAttention-3 \cite{shah2024flashattention3} adapts the algorithm to Hopper GPUs and continues to accumulate \dQ~in global memory with atomics.
In FlashAttention-4 \cite{zadouri2026flashattention4algorithmkernelpipelining}, pairs of thread blocks on Blackwell GPUs exchange half of each $\mathbf{dS}$ block through distributed shared memory, which halves the number of atomic additions to \dQ.

The FlashAttention implementation \cite{dao2026flashattentionrepo} and cuDNN \cite{nvidia2026cudnnsdpabwd} offer deterministic backward passes, which can be slower or use more memory.
DASH \cite{qiang2026dashdeterministicattentionscheduling} reduces this cost with schedules in which no two streaming multiprocessors update the same \dQ~block at the same step; for the causal mask, its schedule balances the work in the same way as \cyclic.
DASH targets determinism on GPUs. 
It keeps \dQ~in global memory and orders the additions with a counter per \dQ~block, and no data moves between streaming multiprocessors.

On other accelerators, implementations with hardware atomics also accumulate \dQ~in global memory in the main backward kernel, as on AMD Instinct GPUs \cite{amd2026composablekernelfmha} and Huawei Ascend \cite{tileai2026tilelangascend}.
Without atomics, the backward pass is split into a \dK/\dV~kernel and a \dQ~kernel that both recompute the attention probabilities, as in the Pallas implementation for TPUs \cite{jax2026pallasflashattention}, or fused into a kernel that writes a partial \dQ~per key block to memory and sums them afterwards \cite{jax2026splashattention}.
To our knowledge, none of these implementations accumulates \dQ~by passing it directly between cores.

\section{Conclusions}
\cyclic~is a version of the FlashAttention-2 backward pass with a causal mask that allows the algorithm to be implemented as a single kernel without atomic accumulations in main memory.
\algname~is an efficient hardware-aware implementation that can overcome the limitations of the main memory bandwidth on devices with a grid of SRAM-rich cores connected by a NoC with programmable data movement, such as Tenstorrent Blackhole.
Future work includes compute optimizations of \algname{} and exploring atomics-free schedules and core-to-core communication for other popular types of attention.

Both algorithms are custom solutions designed for a causal mask. Other masks or other versions of attention may require different approaches.
A general method that derives a schedule and a core placement for an arbitrary mask, with guarantees on their quality, would also be desirable.
Although both algorithms were found by a human, AI coding tools, especially Claude with Fable 5.1 and Codex with GPT-6 Astra, were instrumental in quickly prototyping and implementing the algorithms.
We believe these tools will greatly facilitate generating and prototyping custom solutions for hardware with fully programmable data movement, such as Tenstorrent Blackhole, to unlock the potential that such control provides.

\clearpage
\input{appendix}

\bibliographystyle{plain}
\bibliography{references}

\end{document}

%% file: transport-tables.tex
\begin{table}[htbp]\centering\small
    \begin{tabular}{lrrrrrrr}
    \hline
    $N$ (per head) & 7040 & 14080 & 28160 & 14080 & 28160 & 5632$\times$5 & 5632$\times$5 \\
    $d$ & 64 & 64 & 64 & 128 & 128 & 64 & 128 \\
    $C$ (per head), $B$ & 110, 32 & 110, 64 & 110, 128 & 110, 64 & 110, 128 & 22, 128 & 22, 128 \\
    \hline
    \textbf{\cyclic} &&&&&&& \\
    Full kernel & 2.08 & 4.09 & 8.05 & 7.68 & 15.85 & 1.85 & 3.84 \\
    Movement only & 1.93 & 3.93 & 7.57 & 7.55 & 15.71 & 1.83 & 3.86 \\
    \emph{FlashAttention-2 lower bound} & 1.19 & 2.38 & 4.76 & 4.73 & 9.47 & 1.00 & 2.00 \\
    \hline
    \textbf{\algname} &&&&&&& \\
    Full kernel & 0.84 & 1.56 & 3.79 & 2.09 & 5.37 & 0.78 & 1.12 \\
    Compute only & 0.80 & 1.52 & 3.76 & 2.04 & 5.31 & 0.74 & 1.06 \\
    Movement only & 0.57 & 0.71 & 0.99 & 0.98 & 1.61 & 0.29 & 0.60 \\
    \hline
    \end{tabular}
    \caption{Runtime in milliseconds of one backward launch on Tenstorrent Blackhole, median of five; each column is one shape: rows per head $N$, number of heads (one, or five for the last two columns), head dimension $d$, cores per head $C$, and the resulting block size $B=N/(2C)$ of \Cref{algo:attn-bazyli}.  Movement-only runs the kernels with the arithmetic compiled out. Compute-only skips the communication but performs equivalent computations on SRAM-resident tensors.
    \algname~runs 1.25 to 2.3 times faster than the theoretical lower bound on the execution time of FlashAttention-2 on Tenstorrent Blackhole, while the movement-only experiment runs in as little as one sixth of that bound.
    }
    \label{tab:experiments-1}
    \end{table}
    
    \begin{table}[htbp]
    \centering
    \small
    \begin{tabular}{lrr}
    \hline
    & \multicolumn{2}{c}{\textbf{\algname~equivalent bandwidth}} \\
    \cline{2-3}
    Shape $(N,d,B)$ & Full kernel & Movement only \\
    \hline
    7040, 64, 32                    & 0.72 ($1.4\times$ DRAM peak) & 1.06 ($2.1\times$ DRAM peak) \\
    14080, 64, 64                   & 0.78 ($1.5\times$ DRAM peak) & 1.70 ($3.3\times$ DRAM peak) \\
    28160, 64, 128                  & 0.64 ($1.3\times$ DRAM peak) & 2.46 ($4.8\times$ DRAM peak) \\
    14080, 128, 64                  & 1.16 ($2.3\times$ DRAM peak) & 2.46 ($4.8\times$ DRAM peak) \\
    28160, 128, 128                 & 0.90 ($1.8\times$ DRAM peak) & 3.00 ($5.9\times$ DRAM peak) \\
    5632 $\times$ 5 heads, 64, 128  & 0.66 ($1.3\times$ DRAM peak) & 1.76 ($3.4\times$ DRAM peak) \\
    5632 $\times$ 5 heads, 128, 128 & 0.91 ($1.8\times$ DRAM peak) & 1.70 ($3.3\times$ DRAM peak) \\
    \hline
    Card DRAM peak                & \multicolumn{2}{c}{0.51 (512\,GB/s)} \\
    \hline
    \end{tabular}
    \caption{DRAM-equivalent bandwidth of \algname~in TB/s on Tenstorrent Blackhole, i.e., the DRAM traffic needed for FlashAttention-2 divided by \algname's runtime, for both the full kernel and the movement-only version.
    This is the main memory bandwidth that FlashAttention-2 would require on Tenstorrent Blackhole to match the relay, assuming full main memory bandwidth saturation.
    }
    \label{tab:transport-equiv-relay}
    \end{table}

%% file: appendix.tex
\clearpage
\appendix

\section{Notation and the parity snake}
\label{app:notation}

Throughout the appendix \(C\) is the number of cores, \(T=2C\) is the number of row and column blocks, and \(M=T+1=2C+1\).
Congruences are modulo \(M\) unless stated otherwise. Since \(M\) is odd, \(2\) is invertible modulo \(M\), and \(2C\equiv -1\).
Core \(c\) owns the columns \(c\) and \(M-c=T-c+1\), exactly one of which is odd, and the owner of column \(j\) is
\[
c(j)=\min(j,\,M-j),\qquad 1\le j\le T.
\]

\begin{definition}[Parity-snake ordering]
\label{def:parity-snake}
The parity-snake ordering of the cores \(1,\dots,C\) lists the even cores in increasing order, followed by the odd cores in decreasing order:
\[
2,4,6,\dots,2\left\lfloor\frac{C}{2}\right\rfloor,\;
2\left\lceil\frac{C}{2}\right\rceil-1,\;
2\left\lceil\frac{C}{2}\right\rceil-3,\;
\dots,\;1.
\]
Two cores are \emph{neighbors on the parity snake} if they are consecutive in this ordering. The position \(\pi(c)\in\{1,\dots,C\}\) of core \(c\) in the ordering is
\[
\pi(c)=\frac{c}{2}\ \text{ for even } c,
\qquad
\pi(c)=C+1-\frac{c+1}{2}\ \text{ for odd } c .
\]
\end{definition}

\begin{lemma}[Schedule invariant]
\label{lem:schedule-invariant}
If the pair \((i,j)\) is processed at timestep \(t\), then
\[
t\equiv i+Cj
\qquad\text{and}\qquad
j\equiv 2(i-t) \pmod{M}.
\]
Consequently, row \(i\) is active at timestep \(t\) if and only if \(\bigl(2(i-t)\bigr)\bmod M\in\{1,\dots,i\}\), and if row \(i\) is active at the timesteps \(t\) and \(t+1\) with the columns \(j\) and \(j'\), then \(j'\equiv j-2\).
\end{lemma}

\begin{proof}
The first congruence is established in the proof of \Cref{thm:cyclic-schedule} below. Multiplying it by \(2\) and using \(2C\equiv-1\) gives \(2t\equiv 2i-j\), which is the second one. Conversely, if \(j=\bigl(2(i-t)\bigr)\bmod M\) lies in \(\{1,\dots,i\}\), then \((i,j)\) is a causal pair and \(i+Cj\equiv i+2C(i-t)\equiv t\), so it is the pair of row \(i\) processed at \(t\), because every causal pair is processed exactly once. The last claim follows from \(2(i-t-1)\equiv 2(i-t)-2\).
\end{proof}

\section{Proof of \Cref{thm:cyclic-schedule}}
\label{app:main-proof}

\begin{proof}[Proof of \Cref{thm:cyclic-schedule}]
We first characterize the schedule of a fixed core \(c\). Since addition modulo \(T+1\) is a permutation of \(\{0,\dots,T\}\), the values
\[
m_c(t)=\left(t+\frac{T+2}{2}c\right)\bmod (T+1),
\qquad t=0,\dots,T,
\]
range over all residues in \(\{0,\dots,T\}\) exactly once.

If \(m_c(t)\ge c\), then the core schedules
\[
(i,j)=(m_c(t),c).
\]
As \(m_c(t)\) ranges over \(\{c,c+1,\dots,T\}\), this produces exactly the pairs
\[
(c,c),(c+1,c),\dots,(T,c).
\]

If \(m_c(t)<c\), then the core schedules
\[
(i,j)=\bigl(m_c(t)-c+T+1,\;T-c+1\bigr).
\]
As \(m_c(t)\) ranges over \(\{0,\dots,c-1\}\), the row index ranges over
\[
T-c+1,\;T-c+2,\;\dots,\;T,
\]
so this branch produces exactly the pairs
\[
(T-c+1,T-c+1),\dots,(T,T-c+1).
\]

Therefore core \(c\) computes exactly the valid causal pairs in the two columns
\[
j=c
\qquad\text{and}\qquad
j=T-c+1.
\]
Since the sets
\[
\{c,\;T-c+1\},
\qquad c=1,\dots,T/2,
\]
form a partition of \(\{1,\dots,T\}\), every column block is owned by a unique core. It follows that the union over all cores is exactly
\[
\{(i,j):1\le j\le i\le T\},
\]
and every causal block pair is visited exactly once. This proves (1) and (4a).

Moreover, each core processes
\[
(T-c+1)+c=T+1
\]
block pairs. Since there are \(T/2\) cores, the total number of processed pairs is
\[
\frac{T}{2}(T+1)=\frac{T(T+1)}{2},
\]
which is exactly the number of causal block pairs. Hence the workload is perfectly balanced, proving (3).

Next we show that, at a fixed timestep \(t\), different cores never update the same row block \(\mathbf{dQ}_i\). We first establish the invariant
\[
t \equiv i+\frac{T}{2}j \pmod{T+1}
\]
for every scheduled pair \((i,j)\) at timestep \(t\).

Recall that
\[
m \equiv t+\frac{T+2}{2}c \pmod{T+1}.
\]
If \(m\ge c\), then \(i=m\) and \(j=c\). Therefore
\[
i+\frac{T}{2}j
\equiv
m+\frac{T}{2}c
\equiv
\left(t+\frac{T+2}{2}c\right)+\frac{T}{2}c
\equiv
t+(T+1)c
\equiv t
\pmod{T+1}.
\]
If \(m<c\), then \(i=m-c+T+1\equiv m-c \pmod{T+1}\) and \(j=T-c+1\). Since
\[
\frac{T}{2}j
=
\frac{T}{2}(T-c+1)
=
\frac{T(T+1)}{2}
-
\frac{T}{2}c,
\]
and \(\frac{T(T+1)}{2}\) is divisible by \(T+1\), we have
\[
\frac{T}{2}j
\equiv
-\frac{T}{2}c
\pmod{T+1}.
\]
Hence
\[
i+\frac{T}{2}j
\equiv
(m-c)-\frac{T}{2}c
\equiv
\left(t+\frac{T+2}{2}c\right)-c-\frac{T}{2}c
\equiv t
\pmod{T+1}.
\]
Thus the invariant holds in both branches.

Now suppose two cores process the same row \(i\) at the same timestep \(t\), using columns \(j_1\) and \(j_2\). By the invariant,
\[
i+\frac{T}{2}j_1
\equiv
t
\equiv
i+\frac{T}{2}j_2
\pmod{T+1},
\]
so
\[
\frac{T}{2}(j_1-j_2)\equiv 0 \pmod{T+1}.
\]
Write \(T=2k\). Then \(T+1=2k+1\), and
\[
\gcd\!\left(\frac{T}{2},T+1\right)
=
\gcd(k,2k+1)
=
1.
\]
Therefore \(\frac{T}{2}\) is invertible modulo \(T+1\), and hence
\[
j_1\equiv j_2 \pmod{T+1}.
\]
Since \(j_1,j_2\in\{1,\dots,T\}\), we must have \(j_1=j_2\). But every column is assigned to a unique core, so the two cores coincide. Therefore the row indices assigned at a fixed timestep are pairwise distinct, proving (2).

Finally, we analyze the column reloads. A reload occurs for core \(c\) at timestep \(t>0\) exactly when its assigned column changes between timesteps \(t-1\) and \(t\). Since
\[
m_c(t)\equiv m_c(t-1)+1 \pmod{T+1},
\]
the branch condition \(m_c(t)\ge c\) changes precisely in two cases:
\begin{itemize}
    \item when \(m_c(t)\) wraps from \(T\) to \(0\), switching from \(j=c\) to \(j=T-c+1\);
    \item when \(m_c(t)\) increments from \(c-1\) to \(c\), switching from \(j=T-c+1\) to \(j=c\).
\end{itemize}
Thus a reload occurs for core \(c\) at timestep \(t\) if and only if
\[
m_c(t)\in\{0,c\}.
\]
Since \(m_c(t)\) takes every value in \(\{0,\dots,T\}\) exactly once over the \(T+1\) timesteps, each core undergoes exactly two reloads.

We now show that no two cores reload at the same timestep. Suppose cores \(c_1\) and \(c_2\) both reload at timestep \(t\).

If both hit \(0\), then
\[
m_{c_1}(t)=0,
\qquad
m_{c_2}(t)=0.
\]
Hence
\[
\frac{T+2}{2}c_1
\equiv
\frac{T+2}{2}c_2
\pmod{T+1}.
\]
Writing \(T=2k\), we have
\[
\gcd\!\left(\frac{T+2}{2},T+1\right)
=
\gcd(k+1,2k+1)
=
1,
\]
so \(c_1=c_2\).

If both hit their respective \(c\), then
\[
m_{c_1}(t)=c_1,
\qquad
m_{c_2}(t)=c_2.
\]
Therefore
\[
t+\frac{T+2}{2}c_1\equiv c_1,
\qquad
t+\frac{T+2}{2}c_2\equiv c_2
\pmod{T+1}.
\]
Subtracting gives
\[
(c_1-c_2)\frac{T}{2}\equiv 0 \pmod{T+1}.
\]
Since \(\gcd(\frac{T}{2},T+1)=1\), we again obtain \(c_1=c_2\).

Finally, suppose one core hits \(0\) and the other hits \(c\). Assume
\[
m_{c_1}(t)=0,
\qquad
m_{c_2}(t)=c_2.
\]
Then
\[
t \equiv -\frac{T+2}{2}c_1,
\qquad
t \equiv -\frac{T}{2}c_2
\pmod{T+1}.
\]
Thus
\[
c_1\frac{T+2}{2}
\equiv
c_2\frac{T}{2}
\pmod{T+1}.
\]
Multiplying by \(2\) gives
\[
c_1(T+2)\equiv c_2T \pmod{T+1}.
\]
Since \(T+2\equiv 1\) and \(T\equiv -1 \pmod{T+1}\), this reduces to
\[
c_1\equiv -c_2 \pmod{T+1}.
\]
Hence \(c_1+c_2\) is a multiple of \(T+1\). But \(c_1,c_2\in\{1,\dots,T/2\}\), so
\[
0<c_1+c_2\le T,
\]
which is impossible. Thus the mixed case cannot occur.

Therefore, at most one core reloads at any timestep \(t\). At \(t=0\), no reload occurs: if \(m_c(0)=0\), then \(\frac{T+2}{2}c\equiv0\pmod{T+1}\), which implies \(c=0\); if \(m_c(0)=c\), then \(\frac{T}{2}c\equiv0\pmod{T+1}\), which again implies \(c=0\). Both are impossible for valid cores.

Across the \(T/2\) cores there are exactly
\[
\frac{T}{2}\cdot 2=T
\]
reloads in total. Since these occur among the \(T\) timesteps \(t=1,\dots,T\), and no two reloads share the same timestep, exactly one reload occurs at each timestep \(t=1,\dots,T\). This proves (4b).

Lastly, every reload occurs at a diagonal block. If \(m_c(t)=c\), then the first branch is taken and
\[
(i,j)=(c,c).
\]
If \(m_c(t)=0\), then the second branch is taken and
\[
(i,j)=(T-c+1,T-c+1).
\]
Thus every reload occurs precisely at a diagonal block \((i,i)\). On such blocks, the intra-block causal mask implies that only the lower-triangular part contributes, so the arithmetic workload is reduced relative to a full dense block. This proves (4c).

Combining the above facts, every causal block pair is processed exactly once, no two cores concurrently update the same row block \(\mathbf{dQ}_i\), each \(\mathbf{dK}_j,\mathbf{dV}_j\) is uniquely owned by a single core, and reloads are perfectly distributed at one per timestep. Summing all scheduled contributions therefore yields exactly the standard causal backward gradients.
\end{proof}

\section{The relay with explicit index arithmetic}
\label{app:explicit-relay}

\Cref{algo:row-packet-relay} describes the relay in words: a core obtains the row packet ``from the previous consumer'' and forwards it ``to the next parity-snake consumer''.
Here we give the version in which every such decision is a formula in the core index \(c\) and the timestep \(t\), so that a core needs no table and no knowledge of what the other cores do.
Throughout, \(T=2C\), \(M=T+1=2C+1\), all congruences are modulo \(M\), and we assume \(C\ge 2\).

\paragraph{Schedule.}
As in \Cref{algo:attn-bazyli}, core \(c\) processes at timestep \(t\) the pair
\[
m=\bigl(t+(C+1)c\bigr)\bmod M,
\qquad
(i,j)=
\begin{cases}
(m,\;c), & m\ge c,\\
(m+M-c,\;M-c), & m<c,
\end{cases}
\]
where \(C+1=\frac{T+2}{2}\).
Conversely, the pair \((i,j)\) is processed at timestep \((i+Cj)\bmod M\) by the core
\[
c(j)=\min(j,\,M-j),
\]
and row \(i\) is processed at timestep \(t\) with the column \(\bigl(2(i-t)\bigr)\bmod M\), provided that this number lies in \(\{1,\dots,i\}\); otherwise row \(i\) is inactive at \(t\).

\paragraph{Position on the parity snake.}
Let \(\pi(c)\in\{1,\dots,C\}\) be the position of core \(c\) on the parity snake and \(\kappa(p)\) the core at position \(p\):
\[
\pi(c)=
\begin{cases}
\dfrac{c}{2}, & c \text{ even},\\[2mm]
C+1-\dfrac{c+1}{2}, & c \text{ odd},
\end{cases}
\qquad
\kappa(p)=
\begin{cases}
2p, & p\le \lfloor C/2\rfloor,\\
2(C-p)+1, & p> \lfloor C/2\rfloor .
\end{cases}
\]
Core \(2\) is at position \(1\) and core \(1\) is at position \(C\).
We write \(c^{-}=\kappa(\pi(c)-1)\) and \(c^{+}=\kappa(\pi(c)+1)\) for the two neighbors of core \(c\) on the snake; core \(2\) has no \(c^{-}\) and core \(1\) has no \(c^{+}\).
For example, for \(C=8\) the snake is \(2,4,6,8,7,5,3,1\), so \(\pi(5)=6\), \(5^{-}=7\) and \(5^{+}=3\).

\paragraph{Which column is resident.}
At \(t=0\) every core holds the odd one of its two columns: an odd core \(c\) starts with the pair \(\bigl(C+\frac{c+1}{2},\,c\bigr)\) and an even core \(c\) with the pair \(\bigl(M-\frac{c}{2},\,M-c\bigr)\).
For \(t\ge 1\) the resident column changes exactly when \(i=j\) (\Cref{thm:cyclic-schedule}).
Each core therefore holds its odd column, then its even column, and then its odd column again.
In particular, the running sums \(\mathbf{dK}_j,\mathbf{dV}_j\) have to be read back from main memory only when \(t\ge1\), \(i=j\) and \(j\) is odd; in the other two cases they start from zero.

\paragraph{Where the row packet comes from and where it goes.}
The rule is stated in \Cref{lem:relay-rule} and depends only on the parity of \(j\): packets that are being processed with an odd column move towards core \(1\) (from position \(p\) to \(p+1\)), and packets that are being processed with an even column move towards core \(2\) (from position \(p\) to \(p-1\)).
A packet leaves the relay at core \(2\) after column \(2\), and at core \(1\) after column \(1\), except for the last row \(i=T\), which stays on core \(1\) and continues with column \(T\).

\begin{lemma}[Relay rule]
\label{lem:relay-rule}
Let core \(c\) process the pair \((i,j)\) at timestep \(t\).
\begin{enumerate}
    \item \emph{Next consumer.} Suppose \(t<T\).
    \begin{enumerate}
        \item If \(j\ge 3\), then row \(i\) is processed at \(t+1\) with column \(j-2\) by the core \(c^{+}\) if \(j\) is odd and by the core \(c^{-}\) if \(j\) is even.
        \item If \((i,j)=(T,1)\), then row \(T\) is processed at \(t+1\) with column \(T\) by the same core \(c=1\).
        \item Otherwise, i.e.\ if \(j=2\), or if \(j=1\) and \(i<T\), row \(i\) is inactive at \(t+1\). In this case \(c=j\in\{1,2\}\).
    \end{enumerate}
    \item \emph{Previous consumer.} Suppose \(t\ge 1\).
    \begin{enumerate}
        \item If \(j\le i-2\), then row \(i\) was processed at \(t-1\) with column \(j+2\) by the core \(c^{-}\) if \(j\) is odd and by the core \(c^{+}\) if \(j\) is even.
        \item If \((i,j)=(T,T)\), then row \(T\) was processed at \(t-1\) with column \(1\) by the same core \(c=1\).
        \item Otherwise, i.e.\ if \(j\in\{i-1,i\}\) and \((i,j)\ne(T,T)\), row \(i\) was inactive at \(t-1\), so a new active streak of row \(i\) begins at \(t\).
    \end{enumerate}
\end{enumerate}
\end{lemma}

\paragraph{The wait before a reload.}
In the barrier-free variant (\Cref{algo:relay-no-barrier}), a core that begins a streak of row \(i\) at \(t\ge1\) must know whether row \(i\) has been spilled before, by which endpoint, and at which timestep.
This is also a formula.

\begin{lemma}[Reload condition]
\label{lem:reload-condition}
Let a streak of row \(i\) begin at timestep \(t\ge 1\) with the pair \((i,j)\), so that \(j\in\{i-1,i\}\). Set
\[
(e,\,t')=
\begin{cases}
\bigl(1,\;(i+C)\bmod M\bigr), & j \text{ even},\\
\bigl(2,\;i-1\bigr), & j \text{ odd}.
\end{cases}
\]
If \((i,j)\neq(1,1)\) and \(t'<t\), then the previous active streak of row \(i\) ended at timestep \(t'\) on core \(e\), with column \(e\).
Otherwise row \(i\) has not been active before \(t\).
\end{lemma}

The proofs of both lemmas are given below, after the algorithm. The resulting procedure is \Cref{algo:relay-explicit}.
As a check against \Cref{tab:scheduling} (\(C=8\), \(M=17\)): core \(5\) at \(t=3\) has \(m=(3+9\cdot 5)\bmod 17=14\ge 5\), so it processes \((14,5)\).
Since \(5\le 14-2\) and \(5\) is odd, it receives \(R_{14}\) from \(5^{-}=7\), which processed \((14,7)\) at \(t=2\), and it sends \(R_{14}\) to \(5^{+}=3\), which processes \((14,3)\) at \(t=4\).

\begin{algorithm}[htbp]
\caption{\algname~with explicit index arithmetic, as executed by core \(c\)}
\label{algo:relay-explicit}
\begin{algorithmic}[1]
\Require As in \Cref{algo:row-packet-relay}; \(M=2C+1\); the snake neighbors \(c^{-},c^{+}\) of core \(c\); endpoint counters \(E_1,E_2\), initially \(-1\) (barrier-free variant only).
\For{\(0\le t\le T\)}
    \State \(m\gets (t+(C+1)c)\bmod M\).
    \If{\(m\ge c\)}
        \State \((i,j)\gets(m,\,c)\).
    \Else
        \State \((i,j)\gets(m+M-c,\,M-c)\).
    \EndIf
    \Statex \hspace{\algorithmicindent}\emph{Column state.}
    \If{\(t=0\)}
        \State Load \(\mathbf{K}_j,\mathbf{V}_j\) from DRAM; set \(\mathbf{dK}_j,\mathbf{dV}_j\gets 0\).
    \ElsIf{\(i=j\)}
        \State Write the resident \(\mathbf{dK},\mathbf{dV}\) blocks to DRAM.
        \State Load \(\mathbf{K}_j,\mathbf{V}_j\) from DRAM.
        \State If \(j\) is odd, load \(\mathbf{dK}_j,\mathbf{dV}_j\) from DRAM; otherwise set \(\mathbf{dK}_j,\mathbf{dV}_j\gets 0\).
    \EndIf
    \Statex \hspace{\algorithmicindent}\emph{Row packet \(R_i=(\mathbf{Q}_i,\mathbf{dO}_i,L_i,D_i,\mathbf{dQ}_i)\).}
    \If{\(t=0\)}
        \State Load \(R_i\) from DRAM.
    \ElsIf{\((i,j)=(T,T)\)}
        \State \(R_i\) is already on this core (\(c=1\)).
    \ElsIf{\(j\ge i-1\)} \Comment{a streak of row \(i\) begins}
        \If{\(j\) is even}
            \State \((e,t')\gets(1,\,(i+C)\bmod M)\).
        \Else
            \State \((e,t')\gets(2,\,i-1)\).
        \EndIf
        \If{\(t'<t\) and \((i,j)\ne(1,1)\)}
            \State Wait until \(E_e\ge t'\). \Comment{barrier-free variant only}
        \EndIf
        \State Load \(R_i\) from DRAM.
    \ElsIf{\(j\) is odd}
        \State Receive \(R_i\) from core \(c^{-}\).
    \Else
        \State Receive \(R_i\) from core \(c^{+}\).
    \EndIf
    \Statex \hspace{\algorithmicindent}\emph{Arithmetic, as in \Cref{algo:row-packet-relay}.}
    \State Compute \(\mathbf{S}_i^{(j)},\mathbf{P}_i^{(j)},\mathbf{dP}_i^{(j)},\mathbf{dS}_i^{(j)}\), applying the intra-block causal mask if \(i=j\).
    \State Update \(\mathbf{dQ}_i\gets\mathbf{dQ}_i+\mathbf{dS}_i^{(j)}\mathbf{K}_j\), \(\mathbf{dV}_j\gets\mathbf{dV}_j+(\mathbf{P}_i^{(j)})^T\mathbf{dO}_i\), \(\mathbf{dK}_j\gets\mathbf{dK}_j+(\mathbf{dS}_i^{(j)})^T\mathbf{Q}_i\).
    \Statex \hspace{\algorithmicindent}\emph{Where the packet goes.}
    \If{\(t=T\)}
        \State Write \(\mathbf{dQ}_i\) to DRAM.
    \ElsIf{\(j=2\), or \(j=1\) and \(i<T\)} \Comment{here \(c=j\in\{1,2\}\)}
        \State Write \(\mathbf{dQ}_i\) to DRAM and, once the write is visible, set \(E_c\gets t\).
    \ElsIf{\((i,j)=(T,1)\)}
        \State Keep \(R_i\) on this core.
    \ElsIf{\(j\) is odd}
        \State Send \(R_i\) to core \(c^{+}\).
    \Else
        \State Send \(R_i\) to core \(c^{-}\).
    \EndIf
\EndFor
\State Write the resident \(\mathbf{dK},\mathbf{dV}\) blocks to DRAM.
\end{algorithmic}
\end{algorithm}

\paragraph{Proofs.}
Both proofs use the following description of where the columns sit on the snake.

\begin{lemma}[Columns along the snake]
\label{lem:columns-along-snake}
For \(1\le j\le T\), the owner \(c(j)\) of column \(j\) is at the snake position
\[
\pi(c(j))=
\begin{cases}
\dfrac{j}{2}, & j \text{ even},\\[2mm]
C+1-\dfrac{j+1}{2}, & j \text{ odd}.
\end{cases}
\]
In other words, read from core \(2\) to core \(1\), the snake carries the even columns in the increasing order \(2,4,\dots,T\) and the odd columns in the decreasing order \(T-1,T-3,\dots,1\).
\end{lemma}

\begin{proof}
Let \(j\) be even. If \(j\le C\), then \(c(j)=j\) is even and \(\pi(j)=j/2\). If \(j>C\), then \(c(j)=M-j\) is odd and
\(\pi(M-j)=C+1-\frac{M-j+1}{2}=C+1-\frac{2C+2-j}{2}=\frac{j}{2}\).
Let \(j\) be odd. If \(j\le C\), then \(c(j)=j\) is odd and \(\pi(j)=C+1-\frac{j+1}{2}\). If \(j>C\), then \(c(j)=M-j\) is even and
\(\pi(M-j)=\frac{M-j}{2}=C+1-\frac{j+1}{2}\).
\end{proof}

\begin{proof}[Proof of \Cref{lem:relay-rule}]
By the schedule invariant \(t\equiv i+Cj\) and \(2C\equiv -1\), the column of row \(i\) at timestep \(t\) is \(j\equiv 2(i-t)\). Hence, if row \(i\) is active at \(t+1\), its column there is congruent to \(j-2\), and if it is active at \(t-1\), its column there is congruent to \(j+2\).

\emph{Next consumer.} If \(j\ge3\), then \(1\le j-2\le i\), so \((i,j-2)\) is a causal pair and row \(i\) is active at \(t+1\). By \Cref{lem:columns-along-snake}, \(\pi(c(j-2))=\pi(c(j))+1\) if \(j\) is odd and \(\pi(c(j))-1\) if \(j\) is even. If \(j=2\), then \(j-2\equiv0\) is not a column. If \(j=1\), then \(j-2\equiv T\), which is a causal column for row \(i\) only if \(i=T\); its owner is \(c(T)=1=c(1)\). Finally, \(c(1)=1\) and \(c(2)=2\).

\emph{Previous consumer.} If \(j\le i-2\), then \(3\le j+2\le i\), so row \(i\) was active at \(t-1\) with column \(j+2\), and the position of its owner follows from \Cref{lem:columns-along-snake} as before. If \(j=i-1\), then \(j+2=i+1\), which is either a non-causal column (\(i<T\)) or congruent to \(0\) (\(i=T\)). If \(j=i\), then \(j+2=i+2\), which is a non-causal column for \(i\le T-2\), is congruent to \(0\) for \(i=T-1\), and is congruent to \(1\) for \(i=T\). In the last case row \(T\) was active at \(t-1\) with column \(1\), owned by core \(1=c(T)\).
\end{proof}

\begin{proof}[Proof of \Cref{lem:reload-condition}]
Fix a row \(i\) and a parity. The pairs \((i,j')\) with \(j'\) of this parity are processed at the timesteps \((i+Cj')\bmod M\), and replacing \(j'\) by \(j'-2\) increases the timestep by one modulo \(M\). On the circle of the \(M\) timesteps they therefore form a run of consecutive timesteps which starts with the largest column of this parity not exceeding \(i\) and ends with column \(1\) or \(2\). The two runs of row \(i\) are disjoint.

By \Cref{lem:relay-rule}, the pair \((i,j)\) at which a streak begins has the largest column of its parity, so \(t\) is the first timestep of the run of the parity of \(j\). Let \(t'\) be the last timestep of the other run. This run ends with column \(1\) if \(j\) is even and with column \(2\) if \(j\) is odd, that is, at the timestep \((i+C)\bmod M\) on core \(1\), or at the timestep \((i+2C)\bmod M=i-1\) on core \(2\). The other run is empty only if \(i=1\).

It remains to show that the last active timestep before \(t\) in the linear order \(0,\dots,T\), if there is one, equals \(t'\), and that there is one exactly when \(t'<t\). If the run starting at \(t\) contains both \(T\) and \(0\), it consists of the timesteps \(t,\dots,T\) and \(0,\dots,x\) for some \(x<t\); the other run then lies strictly between \(x\) and \(t\), so \(t'<t\) is the last active timestep before \(t\). Otherwise the run starting at \(t\) contains no timestep smaller than \(t\), and the active timesteps before \(t\) are those of the other run that are smaller than \(t\). If the other run contains both \(T\) and \(0\), its last timestep \(t'\) is smaller than \(t\) and is the largest of them. If it does not, it lies entirely before \(t\) or entirely after it, and correspondingly \(t'<t\) is the last active timestep before \(t\), or \(t'>t\) and row \(i\) has not been active before \(t\).
In all cases the streak that ends at \(t'\) ends with column \(1\) or \(2\), and it is followed by an inactive timestep because \(t\) begins a streak.
\end{proof}

\section{Proofs for the row-packet relay}
\label{app:row-packet-proofs}

\begin{proof}[Proof of \Cref{lem:folded-stride-locality}]
Since \(M=2C+1\), the ownership map folds the column indices as
\[
c(j)=j \quad\text{for } 1\le j\le C,
\qquad
c(j)=M-j \quad\text{for } C+1\le j\le 2C.
\]

First suppose \(3\le j\le C\). Then \(j'=j-2\), so
\[
c(j)=j,
\qquad
c(j')=j-2.
\]
These two cores have the same parity and differ by \(2\). Hence they are
adjacent in the even-increasing part of the parity snake if they are even, and
adjacent in the odd-decreasing part if they are odd. If \(j=1\), then
\(j'\equiv -1\equiv 2C\pmod M\), so
\[
c(j)=1,
\qquad
c(j')=c(2C)=1,
\]
and the transition is a self-transition. If \(j=2\), then \(j'\equiv0\pmod M\),
which is not a valid column index, so there is no consecutive active consumer.

Next suppose \(C+3\le j\le 2C\). Then \(j'=j-2>C\), and
\[
c(j)=M-j,
\qquad
c(j')=M-(j-2)=M-j+2.
\]
Again the two owners have the same parity and differ by \(2\), hence they are
adjacent on the parity snake.

It remains to check the two boundary cases \(j=C+1\) and \(j=C+2\). If
\(j=C+1\), then
\[
c(j)=C,
\qquad
c(j-2)=c(C-1)=C-1.
\]
If \(j=C+2\), then
\[
c(j)=C-1,
\qquad
c(j-2)=c(C)=C.
\]
In either case the two cores are \(C\) and \(C-1\), which are adjacent at the
junction between the even-increasing part and the odd-decreasing part of the
parity snake. This holds whether \(C\) is even or odd.

Thus every valid stride-\(-2\) transition maps to either a self-transition or an
edge of the parity snake.
\end{proof}

\noindent Alternatively, \Cref{lem:folded-stride-locality} follows at once from \Cref{lem:columns-along-snake}: the owners of the columns \(j\) and \(j-2\) are at snake positions that differ by one.

\begin{proof}[Proof of \Cref{lem:row-packet-active-streaks}]
Write \(T=2C\), so the modulus is \(T+1=2C+1\). For a fixed parity of \(j\), we
have
\[
t(j+2)
\equiv
i+C(j+2)
\equiv
i+Cj+2C
\equiv
t(j)-1
\pmod{T+1}.
\]
Therefore the active timesteps arising from odd \(j\)'s form one contiguous
interval on the cyclic timestep circle, and the active timesteps arising from
even \(j\)'s form another contiguous interval on the same circle. These two
arcs are disjoint, because the map \(j\mapsto (i+Cj)\bmod(T+1)\) is injective
on \(\{1,\dots,T\}\), as \(\gcd(C,2C+1)=1\).

When the cyclic timestep circle is cut open into the linear order
\(\{0,1,\dots,T\}\), the cut point lies in at most one of the two disjoint arcs,
so the union of these two parity intervals becomes at most three linear
intervals. These are the active streaks of row \(i\).
\end{proof}

The number of streaks can be given exactly, which also determines the number of row packets that the relay loads from main memory.

\begin{lemma}[Exact streak count]
\label{lem:streak-count}
The number \(s_i\) of active streaks of row \(i\) is
\[
s_i=\begin{cases}
1,&i=1\text{ or }i=T,\\
2,&2\le i\le C,\\
3,&C+1\le i\le T-1.
\end{cases}
\]
Consequently, the total number of streaks is
\[
S=\sum_{i=1}^T s_i=5C-3 ,
\]
whereas \cyclic~loads a row packet \(C(T+1)=C(2C+1)\) times.
\end{lemma}

\begin{proof}
A streak of row \(i\) begins either at \(t=0\) or at some \(t\ge1\). By \Cref{lem:relay-rule}, a streak begins at \(t\ge1\) exactly at the pairs \((i,i)\) with \(i<T\) and \((i,i-1)\) with \(i\ge2\), unless such a pair is itself processed at \(t=0\).
The pair \((i,i)\) is processed at the timestep \(i(C+1)\bmod M\), which is never \(0\). The pair \((i,i-1)\) is processed at the timestep \(\bigl(i(C+1)-C\bigr)\bmod M\); this is \(0\) if and only if \(2i(C+1)\equiv 2C\), that is \(i\equiv-1\), that is \(i=T\).
Finally, row \(i\) is active at \(t=0\) if and only if \(2i\bmod M\le i\), that is, if and only if \(i\ge C+1\).

Hence row \(1\) has the single streak that begins at \((1,1)\). A row \(2\le i\le C\) is inactive at \(t=0\) and has the two streaks that begin at \((i,i)\) and \((i,i-1)\). A row \(C+1\le i\le T-1\) has these two streaks and the one that begins at \(t=0\). Row \(T\) has only the streak that begins at \(t=0\), with the pair \((T,T-1)\). The sum is \(1+2(C-1)+3(C-1)+1=5C-3\).
\end{proof}

\begin{proof}[Proof of \Cref{lem:loads-per-timestep}]
By \Cref{lem:relay-rule}, a streak can begin at \(t\ge1\) only at a diagonal pair \((i,i)\) or at a subdiagonal pair \((i,i-1)\).
By \Cref{lem:schedule-invariant} these pairs are processed at the timesteps
\[
d(i)\equiv i(C+1)
\qquad\text{and}\qquad
s(i)\equiv i(C+1)-C ,
\]
respectively. Since \(\gcd(C+1,M)=\gcd(C+1,C)=1\), the maps \(d\) and \(s\) are injective on \(\{1,\dots,T\}\). Therefore at most one diagonal pair and at most one subdiagonal pair begin a streak at any given timestep, which gives at most two.
Moreover, \(d(i)\equiv s(i')\) means \((i-i')(C+1)\equiv -C\equiv C+1\), that is \(i=i'+1\): if two row packets are loaded at the same timestep \(t\ge1\), they belong to the subdiagonal pair of a row \(i'\) and to the diagonal pair of the row \(i'+1\).
At \(t=0\) there is no previous timestep, so each of the \(C\) cores loads its row packet.
\end{proof}

\begin{lemma}[Opposite edge characterization]
\label{lem:opposite-edge-characterization}
Let \(T=2C\), \(M=T+1\), and \(c(j)=\min(j,M-j)\). Consider two nontrivial
stride-\(-2\) ownership transitions
\[
c(j_1)\to c(j_1-2),
\qquad
c(j_2)\to c(j_2-2),
\]
where all column indices are interpreted modulo \(M\), and residue \(0\) is
excluded because it is not a valid column. These two transitions traverse the
same parity-snake edge in opposite directions only if
\[
j_1+j_2=M+2=T+3.
\]
The only other formal possibility is \(j_1+j_2=2\), which forces
\(j_1=j_2=1\) and gives a self-transition on core \(1\), not a NoC traversal.
\end{lemma}

\begin{proof}
The equality \(c(a)=c(b)\) holds if and only if
\[
a\equiv b \pmod M
\qquad\text{or}\qquad
a\equiv -b \pmod M,
\]
because \(c(\cdot)\) identifies exactly the two reflected residues \(r\) and
\(M-r\).

For the two transitions to traverse the same edge in opposite directions, we
must have
\[
c(j_1)=c(j_2-2),
\qquad
c(j_1-2)=c(j_2),
\]
with both transitions nontrivial. By the preceding observation, this gives
\[
j_1\equiv \pm(j_2-2)\pmod M,
\qquad
j_1-2\equiv \pm j_2\pmod M.
\]
We consider the four sign choices. If both signs are positive, then
\(j_1\equiv j_2-2\) and \(j_1\equiv j_2+2\), hence \(4\equiv0\pmod M\), which is
impossible since \(M\ge3\) is odd. If the first sign is positive and the second
negative, then \(j_1\equiv j_2-2\) and \(j_1\equiv 2-j_2\), hence
\(2j_2\equiv4\), so \(j_2=2\) and \(j_1\equiv0\), which is not a valid column.
If the first sign is negative and the second positive, then \(j_1\equiv 2-j_2\)
and \(j_1\equiv j_2+2\), hence \(2j_2\equiv0\), so \(j_2\equiv0\), again not a
valid column. The only remaining sign choice, both negative, gives
\[
j_1\equiv 2-j_2\pmod M.
\]
Hence
\[
j_1+j_2\equiv2\pmod M.
\]
Since \(j_1,j_2\in\{1,\dots,T\}=\{1,\dots,M-1\}\), this congruence can hold only
as
\[
j_1+j_2=2
\qquad\text{or}\qquad
j_1+j_2=M+2=T+3.
\]
The first case forces \(j_1=j_2=1\). Then \(j_1-2\equiv -1\equiv T\pmod M\),
and both columns \(1\) and \(T\) are owned by core \(1\). Hence this is a
self-transition, not a traversal of a NoC link. Therefore any genuine opposite
traversal of the same parity-snake edge must satisfy
\[
j_1+j_2=M+2=T+3.
\]
\end{proof}

\begin{proof}[Proof of \Cref{lem:noc-collision-free}]
We first exclude two packets that move in the same direction. At every timestep each core processes exactly one pair, and different cores process different rows (\Cref{thm:cyclic-schedule}). A core therefore holds exactly one row packet at timestep \(t\) and sends at most one packet between \(t\) and \(t+1\). Two packets that traverse the same link in the same direction would both be sent by the same core, which is impossible. For the same reason a core receives at most one packet.

It remains to exclude two packets that move in opposite directions. Suppose for contradiction that at timestep \(t\), active row packet \(i_1\)
moves from core \(A\) to core \(B\), while active row packet \(i_2\) moves from
core \(B\) to core \(A\). Let \(j_1\) and \(j_2\) be their respective column
indices at timestep \(t\). Since row-packet movement follows the stride-\(-2\)
consumer order, the corresponding ownership transitions are
\[
c(j_1)\to c(j_1-2),
\qquad
c(j_2)\to c(j_2-2),
\]
with column indices interpreted modulo \(T+1\).

By \Cref{lem:opposite-edge-characterization}, a genuine opposite traversal of
the same edge implies
\[
j_1+j_2=T+3.
\]
Since both rows are scheduled at the same timestep \(t\), the schedule invariant
gives
\[
t \equiv i_1+\frac{T}{2}j_1
\equiv
i_2+\frac{T}{2}j_2
\pmod{T+1}.
\]
Multiplying by \(2\), and using \(T\equiv -1\pmod{T+1}\), gives
\[
2t \equiv 2i_1-j_1
\equiv
2i_2-j_2
\pmod{T+1}.
\]
Therefore
\[
2(i_1-i_2)\equiv j_1-j_2 \pmod{T+1}.
\]
Substituting \(j_1=T+3-j_2\), we obtain
\[
2(i_1-i_2)
\equiv
T+3-2j_2
\equiv
2-2j_2
\pmod{T+1}.
\]
Since \(T+1\) is odd, \(2\) is invertible modulo \(T+1\), so
\[
i_1-i_2\equiv 1-j_2 \pmod{T+1},
\]
or equivalently
\[
i_1\equiv i_2-j_2+1 \pmod{T+1}.
\]
Because the second pair is causal, \(1\le j_2\le i_2\le T\), so
\[
1\le i_2-j_2+1\le T.
\]
Also \(1\le i_1\le T\). Hence the congruence is an equality:
\[
i_1=i_2-j_2+1.
\]

Now apply the causal constraint to the first pair:
\[
j_1\le i_1.
\]
Using \(j_1=T+3-j_2\) and \(i_1=i_2-j_2+1\), this gives
\[
T+3-j_2\le i_2-j_2+1,
\]
hence
\[
i_2\ge T+2.
\]
This contradicts \(i_2\le T\). Therefore no two row packets can traverse the
same parity-snake NoC link in opposite directions at the same timestep.
\end{proof}

\begin{proof}[Proof of \Cref{prop:diagonal-no-relay}]
Let a core process a diagonal pair \((i,i)\) at a timestep \(t\ge1\). By \Cref{lem:relay-rule} (previous consumer, with \(j=i\)), either \((i,i)=(T,T)\) and the core is core \(1\), which already held \(R_T\) at \(t-1\), or row \(i\) was inactive at \(t-1\), so a streak of row \(i\) begins at \(t\) and \(R_i\) is loaded from main memory. In both cases the core does not receive a packet over the NoC at \(t\).
By \Cref{thm:cyclic-schedule}, the column states are reloaded at \(t\ge1\) exactly at the diagonal pairs, so the core that reloads its column state never receives a relayed packet at the same timestep.
\end{proof}

\begin{proof}[Proof of \Cref{lem:endpoint-spill-property}]
Within an active streak, consecutive active timesteps for a fixed row correspond
to the column update
\[
j(t+1)\equiv j(t)-2\pmod{T+1}.
\]
A streak ends at timestep \(t\) if row \(i\) is active at \(t\) but is not active
at \(t+1\). There are two ways this can happen.

First, the stride-\(-2\) update may produce the invalid residue \(0\). This
means
\[
j(t)-2\equiv 0\pmod{T+1}.
\]
Since \(1\le j(t)\le T\), this forces \(j(t)=2\), whose owner is core \(2\).

Second, the stride may wrap from \(j(t)=1\) to \(j(t+1)=T\). If the row is not
active at the next timestep, then this wrapped column is not causal for row
\(i\). The final valid column of the streak is therefore \(j(t)=1\), whose owner
is core \(1\).

Thus every active streak that ends because the row becomes inactive terminates
at column \(1\) or column \(2\), hence at core \(1\) or core \(2\). If a streak
ends only because the global schedule has reached its final timestep, then there
is no later active streak to synchronize with. Therefore every active streak
that is followed by a later active streak ends at core \(1\) or core \(2\).
\end{proof}

\section{The relay without a chip-wide barrier}
\label{app:relay-no-barrier}

\Cref{algo:relay-no-barrier} is the variant of \Cref{algo:row-packet-relay} described in the main text, in which the barrier is replaced by the two endpoint counters. The timestep \(t'\) and the endpoint \(e\) that it uses are given in closed form in \Cref{lem:reload-condition}.

\begin{algorithm}[htbp]
\caption{\algname~without a chip-wide barrier}
\label{algo:relay-no-barrier}
\begin{algorithmic}[1]
\Require Inputs \(\mathbf{Q},\mathbf{K},\mathbf{V},\mathbf{O},\mathbf{dO},L\) in DRAM; \(T=2C\) row/column blocks.
\State Initialize \(\mathbf{dQ},\mathbf{dK},\mathbf{dV}=0\), compute \(D=\mathrm{rowsum}(\mathbf{dO}\circ\mathbf{O})\).
\State Use the cyclic schedule of \Cref{algo:attn-bazyli}; place cores on the parity snake.
\State Initialize endpoint counters \(E_1,E_2\) on cores \(1,2\), initially \(-1\).
\State \(E_e\) records the largest timestep whose spill by core \(e\) is complete and visible.

\For{core \(1\le c\le C\) \textbf{in parallel}}
    \For{\(0\le t\le T\)}
        \State \(m\gets \left(t+\frac{T+2}{2}c\right)\bmod(T+1)\).
        \State Determine
        \[
        (i,j)\gets
        \begin{cases}
        (m,c), & m\ge c,\\
        (m-c+T+1,T-c+1), & m<c.
        \end{cases}
        \]

        \State Ensure column state
        \[
        (\mathbf{K}_j,\mathbf{V}_j,\mathbf{dK}_j,\mathbf{dV}_j)
        \]
        is resident on the owner core of column \(j\).

        \If{\(t\) is internal to an active streak}
            \State Receive
            \[
            R_i=(\mathbf{Q}_i,\mathbf{dO}_i,L_i,D_i,\mathbf{dQ}_i)
            \]
            from the previous parity-snake consumer.
        \ElsIf{\(t\) begins a later active streak of row \(i\)}
            \State Let \(t'\) be the timestep at which the previous active streak of row \(i\) ended,\newline and let \(e\in\{1,2\}\) be the endpoint core that spilled \(R_i\) at \(t'\).
            \State Wait until \(E_e\ge t'\), then load \(R_i\) from DRAM.
        \Else
            \State Load \(R_i\) from DRAM.
        \EndIf

        \State Compute the FlashAttention-2 backward quantities
        \[
        \mathbf{P}_i^{(j)},\qquad \mathbf{dS}_i^{(j)},
        \]
        applying the intra-block causal mask if \(i=j\).

        \State Accumulate into the row packet:
        \[
        \mathbf{dQ}_i
        \gets
        \mathbf{dQ}_i+\mathbf{dS}_i^{(j)}\mathbf{K}_j.
        \]

        \State Accumulate into the column-local gradients:
        \[
        \mathbf{dV}_j
        \gets
        \mathbf{dV}_j+(\mathbf{P}_i^{(j)})^T\mathbf{dO}_i,
        \qquad
        \mathbf{dK}_j
        \gets
        \mathbf{dK}_j+(\mathbf{dS}_i^{(j)})^T\mathbf{Q}_i.
        \]

        \If{row \(i\) is active at timestep \(t+1\)}
            \State Forward updated \(R_i\) to the next parity-snake consumer.
        \ElsIf{row \(i\) has a later active streak}
            \State Write updated \(\mathbf{dQ}_i\) to DRAM and ensure visibility:
            \If{\(c=1\)}
                \State Set \(E_1\gets t\).
            \ElsIf{\(c=2\)}
                \State Set \(E_2\gets t\).
            \EndIf
        \Else
            \State Write final \(\mathbf{dQ}_i\) to DRAM and evict \(R_i\).
        \EndIf
    \EndFor

    \State Write any resident \(\mathbf{dK},\mathbf{dV}\) blocks to DRAM.
\EndFor

\State \textbf{Return} \(\mathbf{dQ},\mathbf{dK},\mathbf{dV}\).
\end{algorithmic}
\end{algorithm}

\section{Main memory traffic and the bandwidth-based lower bound}
\label{app:traffic}

We count the bytes that each algorithm moves to and from main memory.
As in our implementation, the entries of \(\mathbf{Q},\mathbf{K},\mathbf{V},\mathbf{dO}\) take two bytes (bfloat16), and the entries of \(\mathbf{dQ},\mathbf{dK},\mathbf{dV},L,D\) take four bytes (float32).
A block of \(\mathbf{Q}\), \(\mathbf{dO}\), \(\mathbf{K}\) or \(\mathbf{V}\) is then \(2Bd\) bytes, a block of a gradient is \(4Bd\) bytes, and \(L_i\) and \(D_i\) are \(4B\) bytes each. Recall that \(N=BT\).

\paragraph{FlashAttention-2 through main memory.}
Consider any implementation in which, for every causal block pair \((i,j)\), a core reads \(\mathbf{Q}_i,\mathbf{dO}_i,L_i,D_i\) and \(\mathbf{dQ}_i\) from main memory and writes \(\mathbf{dQ}_i\) back, and in which every column state is read once and its gradients are written once. The assignment of pairs to cores and their order are arbitrary, so this includes an implementation with atomic accumulations.
A pair costs \(4Bd+8B+4Bd+4Bd=12Bd+8B\) bytes and a column costs \(4Bd+8Bd=12Bd\) bytes. With \(T(T+1)/2\) pairs and \(T\) columns,
\[
W_{\mathrm{FA2}}
=\frac{T(T+1)}{2}\,(12Bd+8B)+12BdT
=6Nd\,(T+3)+4N\,(T+1).
\]
On a machine with main memory bandwidth \(\beta\), no such implementation runs in less than
\[
\tau_{\mathrm{FA2}}=\frac{W_{\mathrm{FA2}}}{\beta},
\]
which is the bandwidth-based lower bound that we use in \Cref{tab:experiments-1}, with \(\beta=512\) GB/s.

\paragraph{\cyclic.}
\cyclic~moves the row packets in the same way. In addition, every core changes its column state twice instead of once (\Cref{thm:cyclic-schedule}): it reads \(\mathbf{K},\mathbf{V}\) one more time, reads the running sums \(\mathbf{dK},\mathbf{dV}\) of the column that it revisits, and writes \(\mathbf{dK},\mathbf{dV}\) one more time, which is \(4Bd+8Bd+8Bd=20Bd\) bytes per core. Hence
\[
W_{\mathrm{cyclic}}=W_{\mathrm{FA2}}+20BdC=W_{\mathrm{FA2}}+10Nd ,
\]
so the second reload adds a fraction of about \(\frac{5}{3(T+3)}\) to the traffic, which is \(0.7\%\) for \(C=110\).

\paragraph{\algname.}
The relay loads a row packet from main memory once per active streak and writes \(\mathbf{dQ}_i\) back once per active streak. By \Cref{lem:streak-count} there are \(5C-3\) streaks, and the column traffic is that of \cyclic, namely \(24Bd+20Bd=44Bd\) bytes per core. Hence
\[
W_{\mathrm{relay}}=(5C-3)\,(12Bd+8B)+44BdC
\;\approx\; 52\,Nd ,
\]
which no longer grows with the number of blocks, and
\[
\frac{W_{\mathrm{FA2}}}{W_{\mathrm{relay}}}\approx\frac{3T}{26}\approx 0.23\,C .
\]

\paragraph{Main memory traffic of the relay at a single timestep.}
At a timestep \(1\le t<T\) at most two row packets are loaded (\Cref{lem:loads-per-timestep}), at most two are spilled, because a streak can end before the last timestep only on core \(1\) or on core \(2\) (\Cref{lem:relay-rule}), and exactly one core changes its column state (\Cref{thm:cyclic-schedule}). This is at most
\[
2\,(8Bd+8B)+2\cdot 4Bd+20Bd=44Bd+16B
\]
bytes, whereas one row packet is \(8Bd+8B\) bytes. The main memory traffic of a timestep is therefore at most about \(5.5\) row packets, while every core forwards one row packet over one NoC link.
At \(t=0\) every core loads its first row packet and column state, and at \(t=T\) every core writes its final \(\mathbf{dQ}_i\), \(\mathbf{dK}_j\) and \(\mathbf{dV}_j\).